%% file: main.tex
\documentclass{article} 
\usepackage{iclr2027_conference,times}

\input{math_commands.tex}

\usepackage[table]{xcolor}
\definecolor{revisionblue}{RGB}{0,65,145}
\newif\ifshowrevisions
\showrevisionstrue 
\newcommand{\rev}[1]{#1}

\usepackage{hyperref}
\definecolor{citeblue}{RGB}{0,51,153}
\hypersetup{
    colorlinks=true,
    linkcolor=black,
    citecolor=citeblue,
    urlcolor=citeblue
}
\usepackage{url}
\usepackage{amsmath,amssymb,mathtools}
\usepackage{amsthm}
\newtheorem{proposition}{Proposition}

\newtheorem{corollary}{Corollary}
\usepackage{graphicx}
\usepackage{booktabs}
\usepackage{physics}
\usepackage{bbm}
\usepackage{algorithm}
\usepackage{algpseudocode}
\usepackage{wrapfig}
\usepackage{needspace}
\usepackage{multirow}
\usepackage{subcaption}
\title{{\huge GFC:} Geometry-First Corruption for Generative Imitation Learning}

\author{
\parbox{\textwidth}{
\centering
\textbf{
Sheng Liu$^{1,2,3,*}$ \quad 
Yanhao Huang$^{4,*}$ \\[3pt]
Heng Zhang$^{5}$ \quad
Fan Ye$^{2}$ \quad 
Arash Ajoudani$^{6}$ \quad 
Ding Zhao$^{5}$ \quad 
Xiaocong Li$^{1,\dagger}$
}\\[6pt]
\normalfont\small
$^{1}$ Eastern Institute of Technology, Ningbo, China \quad 
$^{2}$ Shanghai Innovation Institute, China \\[2pt]
$^{3}$ Karlsruhe Institute of Technology, Germany \quad 
$^{4}$ University of Nottingham, UK \\[2pt]
$^{5}$ Carnegie Mellon University, USA \quad 
$^{6}$ Istituto Italiano di Tecnologia, Italy\\[5pt]
\textit{Corresponding author: Xiaocong Li (email: \texttt{xiaocongli@eitech.edu.cn})}
}
}

\iclrfinalcopy 
\begin{document}

\maketitle
\begingroup
\renewcommand{\thefootnote}{\fnsymbol{footnote}}
\footnotetext[1]{Equal contribution.}
\endgroup
\raggedbottom

\begin{abstract}
Generative policies model expressive action distributions for robotic manipulation, but standard Gaussian corruption does not explicitly account for dependencies across the action horizon. To address this issue, we propose \textbf{G}eometry-\textbf{F}irst \textbf{C}orruption (GFC), which generates noisy trajectories by applying random deformations to a trajectory-level Riemannian metric.
The metric captures action geometry and temporal coupling and is further refined using cross-segment predictive responses to structured perturbations. At each forward step, a random self-adjoint field deforms the metric through a matrix exponential, and a metric-gradient flow induces trajectory motion without an additional coordinate-noise draw. This connects demonstration geometry along the action horizon with stochastic corruption across successive noising steps. We derive path-wise bounds on trajectory motion and predictive response, and specify reverse-learning objectives and requirements for the terminal source distribution. Experiments in simulation and on real robots demonstrate improved trajectory quality and policy performance. More broadly, GFC offers a stochastic-geometric approach to generative modeling, allowing learned data structure to shape the corruption process itself.
\end{abstract}

\section{Introduction}
\label{sec:introduction}

Generative policies learn distributions over robot actions, allowing them to represent multiple possible ways to perform a task through diffusion or flow-based generation ~\citep{chi2023diffusion,lipman2023flow,zhang2025flowpolicy,black2024pi0}.
These policies often predict an action chunk: a short sequence of future actions ~\citep{zhao2023learningfinegrainedbimanualmanipulation,black2025realtimeexecutionactionchunking}. Successful execution depends on how the actions within this sequence work together. For example, changing the approach to an object can change the contact configuration and the subsequent motion needed to push it. Modeling these relationships is therefore important for generating coherent robot behavior.

The forward corruption process determines how these coordinated sequences are perturbed during training. Standard diffusion policies typically use isotropic Gaussian corruption, which does not explicitly adapt to dependencies across the action horizon~\citep{ho2020ddpm,chi2023diffusion}. The reverse policy can learn these dependencies, but it must do so from the intermediate trajectories produced by the chosen corruption process. Changing the corruption process therefore changes both the distributions encountered during training and the reconstruction tasks faced by the reverse policy. This motivates our central question:\textit{\textbf{ how can structure learned from demonstrations guide the corruption of an entire action sequence?}}

Structured noise and learned forward processes already provide ways to incorporate data structure into corruption~\citep{voleti2022nonisotropic,chang2024warped,daras2023soft,bartosh2024neuralflow}. Geometry offers a complementary perspective. The manifold hypothesis suggests that high-dimensional data may concentrate near lower-dimensional sets, motivating the study of structured variation even when individual actions have Euclidean coordinates~\citep{loaiza2024manifold}. A Riemannian metric describes such variation by assigning a local cost to each direction of change. Riemannian geometry has been used for generation on manifolds
~\citep{debortoli2022riemannian,huang2022riemannian,chen2024riemannian}, and data-induced metrics can shape interpolation paths and local noise~\citep{kapusniak2024metric,bamberger2026metricmatching,bamberger2026cdc}. We investigate how the metric itself can be randomized to construct trajectory corruption.

We propose \textbf{Geometry-First Corruption} (GFC). GFC first estimates dependencies between trajectory segments using a predictor trained to infer a held-out clean segment from the visible segments of a corrupted trajectory. We then perturb the visible segments and measure how much the predicted distribution changes. This predictive response identifies directions to which cross-segment predictions are sensitive. We use these responses to refine a trajectory metric that already accounts for action geometry and temporal variation, assigning greater geometric cost to perturbation directions that induce larger changes in cross-segment predictions. In this way, the metric summarizes how trajectory changes affect learned relationships between segments.

GFC then constructs the forward process by randomly deforming this refined metric. The same random field defines the metric deformation and the energy whose gradient induces trajectory motion under the deformed metric. Each transition therefore produces a corrupted trajectory without an additional draw of coordinate noise. Repeating these transitions gives a forward corruption chain: the learned metric captures relationships within the action horizon, while successive random deformations determine how trajectories change across corruption steps. \rev{Once the forward process is fixed, we use pairs of consecutive corrupted states to train a residual reverse policy and terminal action chunks to fit a conditional source distribution. At deployment, this source supplies an initial sample conditioned on the current observation, and the reverse policy iteratively refines it into an action chunk for execution.}
Our contributions are threefold:
\begin{itemize}
\item Random-metric corruption. We introduce a forward corruption kernel that injects randomness into a trajectory metric and derives trajectory motion from the resulting deformation. A single random field determines both parts of the transition.

\item Response-based trajectory metric refinement and theoretical analysis. We integrate the kernel with a trajectory metric refined by cross-segment predictive responses. We establish finite-step bounds on trajectory motion and predictive response under stated assumptions, and specify the reverse-learning and terminal-source requirements needed to construct a complete generator.

\item Evaluation across geometries and robot tasks. We evaluate GFC on synthetic trajectories, simulated benchmarks, and real-world manipulation tasks. The experiments examine both the geometric effects of corruption and its impact on reverse learning and policy performance, showing improved trajectory quality and task performance in the evaluated settings.
\end{itemize}



\section{Related Work}
\label{sec:related_work}

\textbf{Generative policies.} Diffusion and flow-based policies model distributions over action sequences, allowing robots to represent multiple possible behaviors for the same observation. Recent studies have extended generative policies to support efficient sampling, vision-language conditioning, and streaming execution~\citep{chi2023diffusion,prasad2024consistency,zhang2025flowpolicy,black2024pi0,jiang2025streaming}. Our work studies the forward process that supplies training examples to a reverse policy, with particular attention to dependencies within an
action sequence.

\textbf{Structured corruption and learned forward processes.} The forward process need not be restricted to isotropic Gaussian noise.
General corruption operators, learned forward processes, and stochastic interpolants provide ways to construct alternative probability paths~\citep{daras2023soft,bartosh2024neuralflow,albergo2025stochastic}.
Non-isotropic noise, temporal correlations, function-space models, and Gaussian-process priors can encode additional structure~\citep{voleti2022nonisotropic,chang2024warped,bilos2023stochasticprocess,kerrigan2024functional,kollovieh2025gpflow,molu2026kolmogorov}. Such structure can also depend on state and time. GFC contributes a different transition construction: a
random field deforms a trajectory metric, and motion is derived from that deformation.

\textbf{Geometry for robot motion and generative modeling.} 
Geometric robot learning methods use task or demonstration metrics to compose policies and generate trajectories~\citep{ratliff2018rmp,cheng2021rmpflow,bylard2021pbds,beikmohammadi2021learning,beikmohammadi2023reactive,rozo2025riemann2,li2026gpi}. Exponential-map constructions, Riemannian diffusion, and Riemannian flow matching account for the geometry of non-Euclidean data and robot actions~\citep{Falorsi2019ExpMap,debortoli2022riemannian,huang2022riemannian,chen2024riemannian,braun2024rfmp,ding2025rfmp}. Learned pullback, score-derived, and other data-induced metrics can further guide interpolation paths or local noise ~\citep{arvanitidis2018latent,dekruiff2024pullback,azeglio2025scoremetric,saito2026tangential,kapusniak2024metric,bamberger2026cdc,bamberger2026metricmatching}.


\textbf{Positioning GFC.} 
GFC connects trajectory geometry with stochastic corruption by making the metric itself part of the transition mechanism. Its trajectory metric combines temporal coupling, motivated by Sobolev curve metrics, with predictive sensitivity described by pullback information geometry~\citep{bauer2023manifoldcurves,arvanitidis2022pullinginformationgeometry}. A random field then deforms this metric and determines the energy used to induce trajectory motion. Random and time-dependent geometries provide related mathematical foundations~\citep{arnaudon2008timemetric,lagatta2014geodesics,clarke2015gaussianmetrics,arnaudon2019stochasticshape}. The specific contribution here is to connect response-based trajectory refinement, random metric deformation, and the resulting forward transitions within a generative imitation-learning procedure.

\section{Method: Two-Axis Geometry-First Forward Process}
\label{sec:two_axis_method}

\begin{figure}[t]
\centering
\includegraphics[width=\linewidth]{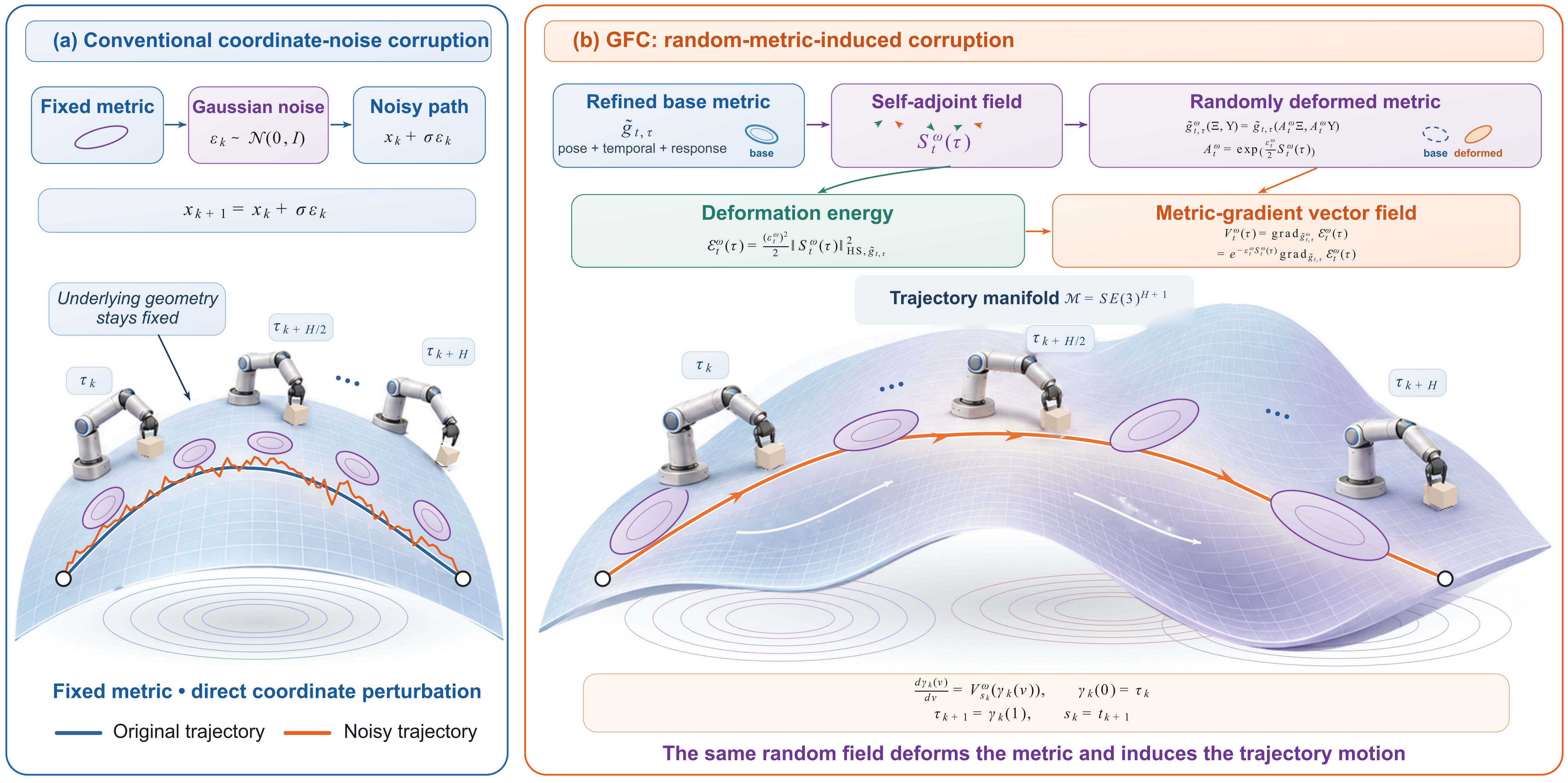}
\caption{\rev{\textbf{Comparison of conventional coordinate-noise corruption and GFC.} Left: Conventional methods perturb trajectories directly with Gaussian noise under a fixed metric, leaving the underlying geometry unchanged. Right: GFC samples a self-adjoint random field to deform the base metric and construct a deformation energy, whose metric gradient induces a continuous flow on the trajectory manifold to produce the corrupted trajectory.}}
\label{fig:gfc_pipeline}
\end{figure}

GFC constructs the training corruptions of a generative policy in two stages.
First, a predictor learns how visible trajectory segments constrain a held-out
segment. We perturb the visible segments and measure changes in this prediction.
The resulting responses refine a trajectory metric, assigning greater local
cost to directions that strongly affect cross-segment predictions. Second,
a random field deforms this metric, and the deformation induces a smooth
trajectory update. Repeated updates form the forward corruption chain (Figure~\ref{fig:gfc_pipeline}).
After fixing the forward corruption process, we train a residual model on pairs of consecutive corrupted states and fit a conditional source distribution to the terminal states. At deployment,
the current observation conditions the source; the reverse model converts
a source sample into an action chunk. The response predictor learns the geometry, whereas the
reverse policy generates actions.

We use $h$ for position within an action chunk, $t\in[0,1]$ for corruption
time, and $\nu\in[0,1]$ for integration within one transition. The parameters
$\phi$, $\psi$, $\theta$, and $\eta$ belong to the response predictor,
metric refinement, reverse policy, and terminal source, respectively;
$\omega$ denotes a random-field realization. We first define the base metric
and random kernel, then describe response refinement and reverse learning.
Appendices~\ref{sec:notations}--\ref{app:proofs} provide notation,
geometric background, and proofs.

\subsection{Base trajectory geometry}
\label{sec:base_geometry}

For pose trajectories, let $\mathcal P=SE(3)$ and
$\mathcal M=\mathcal P^{H+1}$. A trajectory is a point
$\tau=(x_0,\ldots,x_H)\in\mathcal M$; it is not itself the manifold.
A tangent vector is $\Xi=(\xi_0,\ldots,\xi_H)\in T_\tau\mathcal M$,
where $\xi_h\in T_{x_h}\mathcal P$. Write
$\Upsilon=(\zeta_0,\ldots,\zeta_H)$ for a second tangent vector.
The same construction applies to Euclidean action chunks by replacing
$\mathcal P$ with the task's action space.

To compare perturbations at different poses, we express them in the common
Lie algebra using left trivialization~\citep{sola2018lefttrivialization}:
$\widetilde\xi_h=\mathrm dL_{x_h^{-1}}\xi_h\in\mathfrak{se}(3)$ and
$\widetilde\zeta_h=\mathrm dL_{x_h^{-1}}\zeta_h$.
Here $L_{x_h^{-1}}(y)=x_h^{-1}y$, and $\vee$ maps a Lie-algebra element
to its six-dimensional coordinate vector. For a positive-definite matrix
$W$, define
$g_{x_h}^{\mathcal P}(\xi_h,\zeta_h)
=(\widetilde\xi_h^\vee)^\top W\widetilde\zeta_h^\vee,
\quad
 g_\tau^{\mathrm{prod}}(\Xi,\Upsilon)
 =\sum_{h=0}^{H}g_{x_h}^{\mathcal P}(\xi_h,\zeta_h)$.
Let $\Delta t>0$ denote the physical sampling interval, and set
$D_h^{\mathrm{LT}}\Xi=(\widetilde\xi_{h+1}-\widetilde\xi_h)/\Delta t$.
The base trajectory metric is
\begin{equation}
g_\tau^{\mathcal M}(\Xi,\Upsilon)
=g_\tau^{\mathrm{prod}}(\Xi,\Upsilon)
+\lambda\sum_{h=0}^{H-1}
\langle D_h^{\mathrm{LT}}\Xi,D_h^{\mathrm{LT}}\Upsilon\rangle_{\mathfrak{se}(3)},
\qquad \lambda\geq0.
\label{eq:base_temporal_metric}
\end{equation}
The first term measures pose perturbations; the second couples neighboring
actions by penalizing rapid variation of these perturbations along the horizon.

\subsection{Random metric kernel}
\label{sec:random_metric_kernel}

The noise kernel plays a central role in the forward corruption process. Existing Riemannian noise mechanisms, such as exponential-map-based perturbations \citep{Falorsi2019ExpMap} and fixed-metric Brownian motion \citep{debortoli2022riemannian}, define stochastic transitions over samples under a fixed underlying geometry. In contrast, we propose a geometry-aware noise kernel (Random metric kernel) that first deforms the Riemannian metric and then induces the corresponding stochastic transition in the sample space. 
\emph{Although the random metric kernel is introduced in the context of $SE(3)$, the construction is not specific to $SE(3)$ and can extend naturally to arbitrary Riemannian manifolds.}

\paragraph{Random deformation of the metric.}

Let $\mathcal G^{\mathcal M}$ denote the space of Riemannian metrics on
$\mathcal M$. A metric-deformation operator
$\Phi_{\varepsilon}:\mathcal G^{\mathcal M}\times\mathcal Z
\to\mathcal G^{\mathcal M}$ maps a reference metric and random input
$Z\in\mathcal Z$ to another positive-definite metric:
$\widetilde g_{t,\tau}^{\omega}
=\Phi_{\varepsilon_t}(g^{\mathcal M},Z^\omega)_\tau,
\quad \Phi_0(g,Z)=g$.
Here $\varepsilon_t\geq0$ is the prescribed corruption-amplitude schedule;
randomness enters through the field realization $\omega$. For fixed $t$,
let $S_\tau^\omega:T_\tau\mathcal M\to T_\tau\mathcal M$ be a smooth
self-adjoint field:
\begin{equation}
g_\tau^{\mathcal M}(S_\tau^\omega\Xi,\Upsilon)
=g_\tau^{\mathcal M}(\Xi,S_\tau^\omega\Upsilon).
\label{eq:field_self_adjoint}
\end{equation}
We use the deformation
\begin{equation}
\widetilde g_{t,\tau}^{\omega}(\Xi,\Upsilon)
=g_\tau^{\mathcal M}
 \left(e^{\varepsilon_t S_\tau^\omega/2}\Xi,
       e^{\varepsilon_t S_\tau^\omega/2}\Upsilon\right).
\label{eq:noise_metric}
\end{equation}
The matrix exponential preserves positive definiteness. In this subsection
the reference metric is $g^{\mathcal M}$; the full method replaces it with
the response-refined metric introduced below.

\paragraph{Metric-induced trajectory update.}


Metric deformation alone does not move a trajectory; an additional mechanism is therefore required to induce motion. One option is to introduce a second random field, but this would obscure whether the corruption arises from the deformed geometry or from direct trajectory-space noise. We therefore use a single random field to generate the deformed metric in Eq.~\ref{eq:noise_metric}.
Several single-field realizations are possible. The same field may jointly determine the metric deformation and trajectory update, or the deformed metric may deterministically guide the trajectory, e.g., along a Riemannian gradient direction. In our implementation, the same random field determines both the metric deformation and a scalar deformation energy. The gradient of this energy under the deformed metric induces trajectory motion without introducing an additional random field.
To quantify the local magnitude of the metric deformation, we define
\begin{equation}
\varphi_t^\omega(\tau)
:=
\frac{1}{2}
\left\|
\varepsilon_t S_\tau^\omega
\right\|_{HS,g_\tau^{\mathcal M}}^2
=
\frac{\varepsilon_t^2}{2}
\left\|
S_\tau^\omega
\right\|_{HS,g_\tau^{\mathcal M}}^2 .
\label{eq:deformation_energy}
\end{equation}
For an endomorphism
$B:T_\tau\mathcal M\rightarrow T_\tau\mathcal M$, the corresponding
Hilbert--Schmidt norm is
$\|B\|_{HS,g_\tau^{\mathcal M}}^2
:=
\sum_{i=1}^{6(H+1)}
g_\tau^{\mathcal M}(Be_i,Be_i)$,
where $\{e_i\}_{i=1}^{6(H+1)}$ is any
$g_\tau^{\mathcal M}$-orthonormal basis of $T_\tau\mathcal M$, i.e.,
$g_\tau^{\mathcal M}(e_i,e_j)=\delta_{ij}$.
We then define the deformation-induced vector field using the random metric
$\tilde g_{t,\tau}^{\omega}$ from Eq.~\ref{eq:noise_metric}:
\begin{equation}
V_t^\omega(\tau)
:=
\operatorname{grad}_{\tilde{g}_{t,\tau}^{\omega}}
\varphi_t^\omega(\tau).
\label{eq:random_gradient}
\end{equation}

\begin{proposition}[Gradient under metric deformation] \label{prop:Gradient under metric deformation}
Under the metric deformation in
Eq.~\ref{eq:noise_metric}, the vector field in
Eq.~\ref{eq:random_gradient} satisfies
\begin{equation}
V_t^\omega(\tau)
=
e^{-\varepsilon_t S_\tau^\omega}
\operatorname{grad}_{g^{\mathcal M}_\tau}
\varphi_t^\omega(\tau).
\label{eq:gradient_relation}
\end{equation}
\end{proposition}

The deformation has two roles: it defines the scalar energy and changes how
that energy's differential is converted into a direction of motion.
Keeping the energy fixed but replacing the factor
$e^{-\varepsilon_tS_\tau^\omega}$ by $I$ gives the well-defined field
$V_{\mathrm{base},t}^{\omega}
=\operatorname{grad}_{g_\tau^{\mathcal M}}\varphi_t^\omega$.
This removes the metric-dependent preconditioning, while retaining a random
energy and hence a generally nonzero gradient. It is distinct from setting
$\varepsilon_t=0$, which also sets the deformation energy to zero.
For bounded $S_\tau^\omega$ and small $\varepsilon_t$,
$e^{-\varepsilon_tS_\tau^\omega}
=I-\varepsilon_tS_\tau^\omega+O(\varepsilon_t^2)$.
The existing Exp-map and Brownian baselines use different transition laws;
they do not isolate this factor.

Finally, the corrupted sample is induced by the integral curve of this
vector field. Let $\nu\in[0,1]$ and
$\gamma_t^\omega(\nu)\in\mathcal M$ satisfy
\begin{equation}
\frac{\partial\gamma_t^\omega(\nu)}{\partial\nu}
=
V_t^\omega\!\left(\gamma_t^\omega(\nu)\right),
\qquad
\gamma_t^\omega(0)=\tau,
\label{eq:gradient_flow}
\qquad
F_t^{\tilde{g}_{t,\tau}^{\omega}}(\tau,\omega)=\gamma_t^\omega(1).
\end{equation}
Along this flow, let $\dot{\gamma}_t^\omega:=\frac{\partial\gamma_t^\omega(\nu)}{\partial\nu}$,
\begin{align}
\frac{\mathrm d}{\mathrm d\nu}
\varphi_t^\omega(\gamma_t^\omega(\nu))
=
\|\dot{\gamma}_t^\omega(\nu)\|_{\tilde g_{t,\gamma_t^\omega(\nu)}^\omega}^{2}
\ge 0,
\end{align}
For any measurable $\mathcal A\subseteq\mathcal M$, the kernel is
 $K_t^{\tilde{g}_{t,\tau}^{\omega}}(\mathcal A\mid\tau)
 =\Pr_\omega\!\left[F_t^{\tilde{g}_{t,\tau}^{\omega}}(\tau,\omega)\in\mathcal A\right]$.


\subsection{Horizon refinement through conditional responses}
\label{sec:horizon_refinement}

The base metric couples action perturbations through pose geometry and
temporal variation. We refine it using cross-segment predictions learned from
expert trajectories and their corrupted versions.

\paragraph{Learning cross-segment distributions.}
Let $\mathcal I=\{0,\ldots,H\}$, and let $\mathcal B$ be a finite set of
nonempty proper blocks $B\subset\mathcal I$, with complement $\bar B$.
Choose the blocks so that every action index occurs in both visible and
held-out blocks. For a fixed reference measure $\mu_B$ on
$\mathcal P^{|B|}$, define the conditional density
 $q_{\phi,t}^{B}(z_B\mid\tau)
 :=q_\phi(z_B\mid\tau_{\bar B},t,B),\quad z_B\in\mathcal P^{|B|}$.

The predictor never receives $\tau_B$. Generate training pairs
$(\tau_0,\tau_t,t)$ using the random metric kernel with unrefined reference
metric $g^{\mathcal M}$ (equivalently, $\alpha=0$), and denote this law by
$\mathcal D_{\mathrm{ref}}$. The random metric deformation is retained.
Fit the predictor with
\begin{equation}
 \mathcal L_{\mathrm{resp}}(\phi)
 =\mathbb E_{\mathcal D_{\mathrm{ref}}}
  \mathbb E_{B\sim\mathrm{Unif}(\mathcal B)}
  [-\log q_{\phi,t}^{B}(\tau_{0,B}\mid\tau_t)].
 \label{eq:response_predictor_training}
\end{equation}
We then freeze $\phi$. This predictor is fitted before the refinement changes
the forward process. It need not equal the true conditional law of the
refined chain.

\paragraph{Structured horizon probes.}
For smooth temporal basis functions $b_m$, construct
\begin{equation}
 \widetilde\xi_h^{(j)}
 =\sum_{m=1}^{M_b}c_{j,m}b_m(h),\qquad
 c_{j,m}\in\mathfrak{se}(3),\qquad
 \xi_h^{(j)}=\mathrm dL_{x_h}\widetilde\xi_h^{(j)}.
 \label{eq:structured_h_perturbation}
\end{equation}
Normalize each nonzero $\Xi_\tau^{(j)}=(\xi_h^{(j)})_{h=0}^H$ under
$g_\tau^{\mathcal M}$. Let $\operatorname{Exp}^{\mathcal M}$ be the
Riemannian exponential of the full base metric, including its temporal term.
For sufficiently small $\delta>0$, set
\begin{equation}
 \begin{aligned}
 \tau^{\pm,j}
 &=\operatorname{Exp}^{\mathcal M}_\tau(\pm\delta\Xi_\tau^{(j)}),\\
 r_j^\delta(t,\tau)
 &=\frac{1}{|\mathcal B|\delta^2}
 \sum_{B\in\mathcal B}\sum_{\sigma\in\{-,+\}}
 D_{\mathrm{KL}}\!\left(
 q_{\phi,t}^{B}(\cdot\mid\tau)
 \,\middle\|\,
 q_{\phi,t}^{B}(\cdot\mid\tau^{\sigma,j})\right).
 \end{aligned}
 \label{eq:directional_deviation}
\end{equation}
Only visible components enter each prediction. A large response means that
the probe changes predictions of other segments. It measures predictive
sensitivity, not distance from expert support or physical feasibility.

\paragraph{Local response geometry.}
Assume positive densities on a common support, twice differentiable dependence
on $\tau$, and the integrability conditions for differentiating under the
integral. Define
\begin{equation}
 \begin{aligned}
 \mathcal H_{t,\tau}(\Xi,\Upsilon)
 &=\frac1{|\mathcal B|}\sum_{B\in\mathcal B}
 \mathbb E_{z_B\sim q_{\phi,t}^B(\cdot\mid\tau)}
 [\mathrm d_\tau\ell_{t,z_B}^B[\Xi]\,
  \mathrm d_\tau\ell_{t,z_B}^B[\Upsilon]],\\
 \ell_{t,z_B}^B(\rho)&=\log q_{\phi,t}^B(z_B\mid\rho).
 \end{aligned}
 \label{eq:conditional_response_tensor}
\end{equation}
This is a positive-semidefinite average of pullback Fisher
tensors~\citep{arvanitidis2022pullinginformationgeometry}. The two KL terms in
Eq.~\ref{eq:directional_deviation} each contribute half the quadratic term,
so
\begin{equation}
 r_j^\delta(t,\tau)
 =\mathcal H_{t,\tau}(\Xi_\tau^{(j)},\Xi_\tau^{(j)})+o(1),
 \qquad\delta\to0.
 \label{eq:response_metric_limit}
\end{equation}
Joint probes can reveal cross-action terms. The tensor defines an intrinsic geometric quantity when the predictive distributions, reference measures, and tangent vectors are transformed consistently under coordinate changes.

\paragraph{A smooth positive-definite refinement.}
To avoid evaluating predictive responses inside every kernel update, fit
$R_\psi(t,\tau)=L_\psi(t,\tau)L_\psi(t,\tau)^\star,\quad
 L_\psi(t,\tau):\mathbb R^r\to T_\tau\mathcal M$,
where $\star$ uses $g_\tau^{\mathcal M}$ and the Euclidean inner product.
Thus $R_\psi$ is self-adjoint and positive semidefinite. Minimize
\begin{equation}
 \begin{aligned}
 \mathcal L_{\mathrm{met}}(\psi)
 =\mathbb E_{\mathcal D_{\mathrm{ref}}}\Bigg[
 &\frac1J\sum_{j=1}^J
 \left(g_{\tau_t}^{\mathcal M}
 (R_\psi(t,\tau_t)\Xi_{\tau_t}^{(j)},\Xi_{\tau_t}^{(j)})
 -r_j^\delta(t,\tau_t)\right)^2\\
 &+\lambda_R\|R_\psi(t,\tau_t)\|_{\mathrm{HS},g_{\tau_t}^{\mathcal M}}^2
 \Bigg].
 \end{aligned}
 \label{eq:metric_refinement_fit_v2}
\end{equation}
Finite probes and a rank constraint do not identify the full tensor. The fit
supervises the probed quadratic forms. For $\alpha\ge0$, define
\begin{equation}
 \begin{aligned}
 g_{\psi,t,\tau}^{\mathcal M}(\Xi,\Upsilon)
 &=g_\tau^{\mathcal M}\!
 \left((I+\alpha R_\psi)^{1/2}\Xi,
       (I+\alpha R_\psi)^{1/2}\Upsilon\right)\\
 &=g_\tau^{\mathcal M}(\Xi,\Upsilon)
   +\alpha g_\tau^{\mathcal M}(R_\psi(t,\tau)\Xi,\Upsilon).
 \end{aligned}
 \label{eq:refined_metric_v2}
\end{equation}
This is positive definite and recovers the base metric at $\alpha=0$.
It adds cost to directions with large fitted predictive response.
In the full kernel, replace every occurrence of the reference metric
$g_\tau^{\mathcal M}$ in the deformation, self-adjointness condition, energy,
and gradient by $\bar g_{t,\tau}=g_{\psi,t,\tau}^{\mathcal M}$.
The random metric $\widetilde g_{t,\tau}^{\omega}$ is then obtained by
applying Eq.~\ref{eq:noise_metric} to $\bar g$; it is not identified with
$\bar g$ itself. The fitted parameters $\phi,\psi$ are frozen,
while metric values still vary with $(t,\tau)$.

\subsection{Forward transitions and reverse learning}
\label{sec:t_axis_process}

\paragraph{Stochastic metric evolution.}
One finite expansion of the random deformation field is
\begin{equation}
 S_t^\omega(\tau)
 =\sum_{m=1}^{M_s}z_m\rho_m(\tau)\mathsf B_m(t,\tau),\qquad
 z_m\overset{\mathrm{iid}}{\sim}\mathcal N(0,1),
 \label{eq:random_field_expansion_t}
\end{equation}
where $\rho_m$ are smooth scalar functions and $\mathsf B_m$ are smooth
$g_{\psi,t,\tau}^{\mathcal M}$-self-adjoint operators. A single coefficient
vector is held fixed during one internal flow. The field law is part of the
kernel specification; smoothness alone does not specify a unique law.

Let $0=t_0<\cdots<t_K=1$ and select $s_k\in(t_k,t_{k+1}]$ as the
evaluation time of each transition. This avoids forcing the first transition
to be the identity when $\varepsilon(0)=0$. With independent field draws,
\begin{equation}
 \begin{aligned}
 \tau_{t_{k+1}}&=F_{s_k}^{\psi}(\tau_{t_k},\omega_k),\qquad
 K_k^\psi=K_{s_k}^{g_\psi},\\
 q_\psi(\mathrm d\tau_{t_0:t_K}\mid c)
 &=p_{\mathrm{data}}(\mathrm d\tau_{t_0}\mid c)
   \prod_{k=0}^{K-1}K_k^\psi(\mathrm d\tau_{t_{k+1}}\mid\tau_{t_k}).
 \end{aligned}
 \label{eq:forward_markov_chain}
\end{equation}
Here $F_t^\psi$ denotes Eq.~\ref{eq:gradient_flow} with the refined metric.
The step convention also defines the reference chain used for
$\mathcal D_{\mathrm{ref}}$. That dataset records the noising label supplied
to the predictor at each sampled state.
The horizon module supplies deterministic response geometry; the sampled
operator field supplies transition randomness.
To introduce correlations between successive random-field realizations, we use
 $z_{k+1,m}=\varrho z_{k,m}
 +\sqrt{1-\varrho^2}\,\eta_{k+1,m},~
 |\varrho|<1,~\eta_{k+1,m}\overset{\mathrm{iid}}{\sim}\mathcal N(0,1)$.
Starting with standard normal $z_0$ gives stationary coefficients. The Markov
state is then $(\tau_{t_k},z_k)$, and source and reverse models must account
for this latent state. The remaining discussion uses independent draws.

\paragraph{Relation to correlated coordinate noise.}
Coordinate covariances can also encode horizon dependence and vary with
state and time. Our distinction is the construction of the transition law:
predictive responses define a metric, a random field deforms that metric,
and the resulting energy and gradient induce motion. 

\paragraph{Terminal source.}
\label{sec:reverse_learning}
The frozen forward chain induces the conditional terminal law
\begin{equation}
p_T^\psi(\cdot\mid c)
=p_{\mathrm{data}}(\cdot\mid c)K_0^\psi\cdots K_{K-1}^\psi.
\label{eq:terminal_law}
\end{equation}
Gaussian field coefficients do not imply Gaussian terminal trajectories:
the state-dependent metric deformation and flow integration are nonlinear.
In general, the terminal distribution after a finite number of transitions need not be a standard Gaussian. Our robot implementation fits a conditional source
$r_\eta(\cdot\mid c)$ to terminal samples from this frozen chain
(Appendix~\ref{app:real_details}). At deployment, the current observation
conditions the source; no clean or corrupted test demonstration is needed.
Robotic action generation uses the fitted conditional terminal source described in
Appendix~\ref{app:real_details}.

\paragraph{Implemented reverse objective.}
Let $\mathbf{x}_k \in \mathbb{R}^D$ be the normalized action-chunk
representation of $\tau_{t_k}$, where $k$ indexes the corruption step.
We distinguish $\mathbf{x}_k$ from $x_h$, which denotes an individual
pose at horizon position $h$.
For each demonstration and
observation $(\mathbf x_0,c)$, a frozen forward realization produces
$\mathbf x_{0:K}$. We train the residual predictor $d_\theta$ using
\begin{equation}
\mathcal L_{\mathrm{rev}}(\theta)
=\mathbb E_{(\mathbf x_0,c)\sim p_{\mathrm{data}},\,\omega,\,
 k\sim\mathrm{Unif}\{1,\ldots,K\}}
\left[\frac{1}{D}
\left\|d_\theta(\mathbf x_k,k,c)
 -(\mathbf x_{k-1}-\mathbf x_k)\right\|_2^2\right].
\label{eq:reverse_residual_objective}
\end{equation}
Here $\omega$ includes all field draws, and each adjacent pair comes from
the same forward realization. For robot generation, sample
$\mathbf x_K\sim r_\eta(\cdot\mid c)$ and apply
\begin{equation}
\mathbf x_{k-1}=F_{\theta,k}(\mathbf x_k,c)
:=\mathbf x_k+d_\theta(\mathbf x_k,k,c),\qquad k=K,\ldots,1.
\label{eq:reverse_residual_sampling}
\end{equation}
This objective supervises reverse transitions; it does not alone guarantee
matching of the generated and demonstration distributions. With finite second
moments and Lipschitz reverse maps, the bound in
Appendix~\ref{app:reverse_distribution_bound} separates terminal-source mismatch
from accumulated population reconstruction errors. Small empirical training
loss alone does not establish either distributional matching or absence of
mode loss. The population MSE minimizer is a conditional mean residual,
which can have irreducible error when the preceding state is ambiguous.

GFC specifies a forward kernel rather than requiring a flow-matching reverse
model. The continuous metric-gradient flow above constructs each forward
transition; the implemented reverse policy uses the discrete residual updates
in Eq.~\ref{eq:reverse_residual_sampling}. Other reverse formulations require
their own objectives and consistency conditions. The response predictor
$q_\phi$ is separate from $d_\theta$ and is used to learn the metric.

\section{Experiments}
\label{sec:experiments}

We evaluate our method from three perspectives. First, we study the intrinsic behavior of the proposed geometry-first corruption process through synthetic experiments (Q1--Q2).
Q1 investigates whether randomizing trajectory geometry preserves geometric structure better than coordinate-based corruption under matched noise strength. 
Q2 examines whether structured forward corruption facilitates learning of the reverse generation process.
Second, we evaluate the practical impact on generative imitation learning through robot manipulation and navigation benchmarks with
different action dimensions (Q3--Q5). 
These experiments investigate whether the geometric benefits observed on synthetic trajectories translate into improved robot policy performance.
Furthermore, we conduct several real-world manipulation experiments to validate our method.

\subsection{Synthetic Geometry and Reverse Learning}
\label{sec:synthetic_studies}

\begin{figure*}[t]
    \centering
    \includegraphics[width=0.98\textwidth]{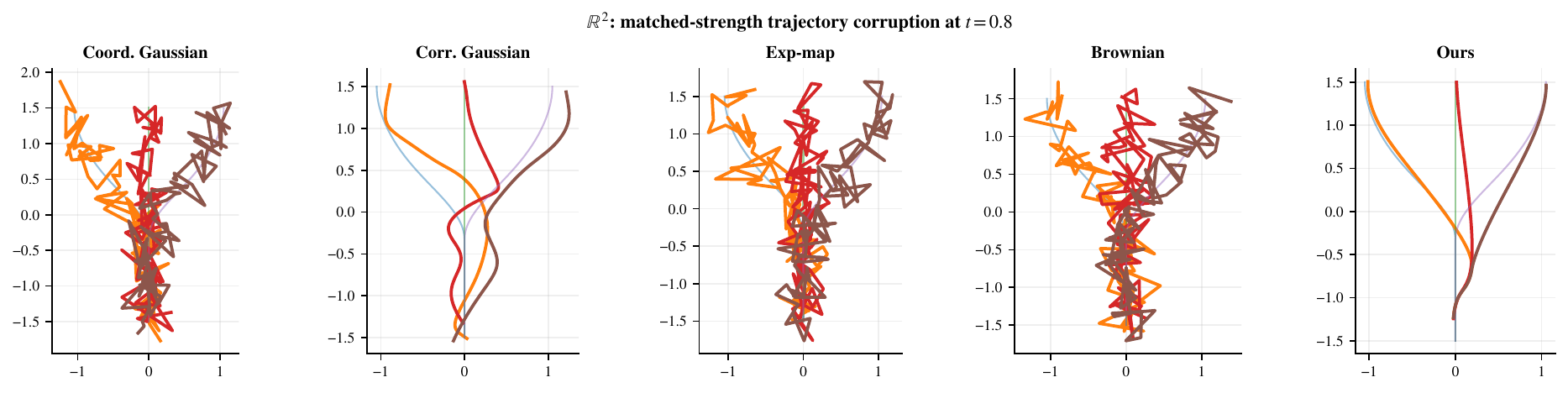}
    \par\medskip
    \includegraphics[width=0.98\textwidth]{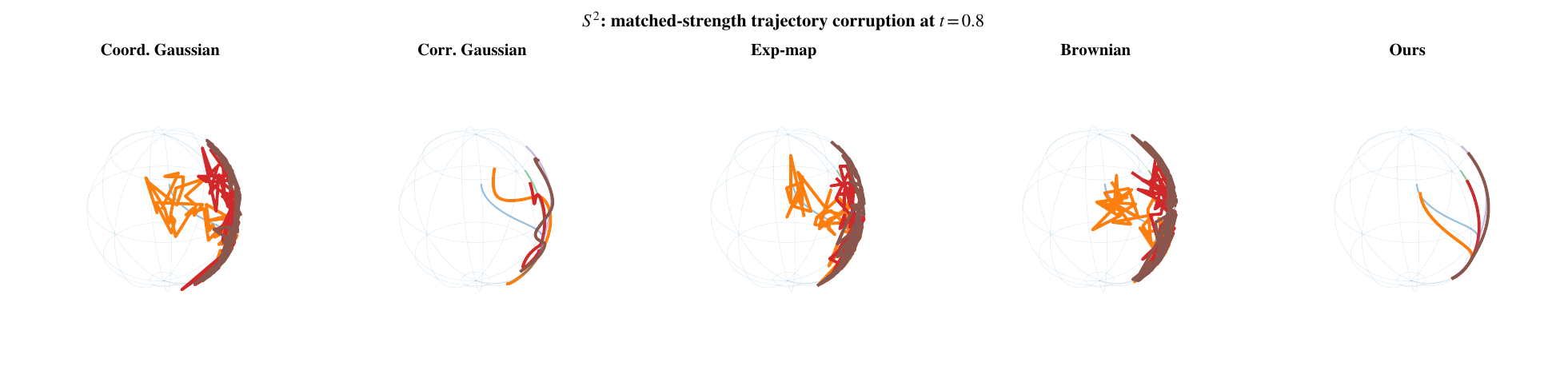}
    \par\medskip
    \includegraphics[width=0.98\textwidth]{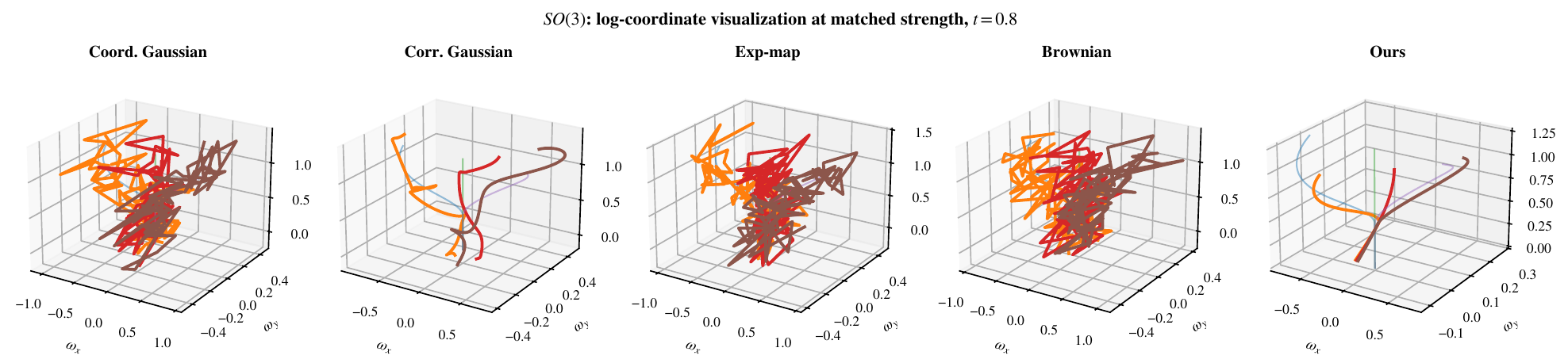}
    \caption{Matched-strength trajectory corruption at $t=0.8$.
    Rows show $\mathbb{R}^2$, $S^2$, and $SO(3)$, respectively.
    Thin curves are clean trajectories and thick curves are corrupted ones.
    All methods have the same intrinsic RMS displacement.
    Rotations are displayed in logarithmic coordinates; perturbations and
    geometry metrics are evaluated intrinsically.}
    \label{fig:qualitative_corruption}
    \label{fig:qualitative_r2}
    \label{fig:qualitative_s2}
    \label{fig:qualitative_so3}
\end{figure*}

\paragraph{Forward corruption (Q1).}
\label{sec:random_metric_benchmark}
We compare corruption of branching trajectories on $\mathbb{R}^2$, $S^2$, and
$SO(3)$. All methods are matched to the same intrinsic RMS displacement,
$r_t=0.30t$, using rescaling only for this controlled diagnostic.
Figure~\ref{fig:qualitative_corruption} shows representative trajectories
in all three spaces. Table~\ref{tab:cross_space_corruption} compares our kernel with correlated
Gaussian noise.
Random metric corruption has lower local-geometry distortion, roughness, and
path-length distortion in all three spaces. The local-geometry gap is larger
on $S^2$ and $SO(3)$ than on $\mathbb{R}^2$. Appendix~\ref{app:q1_details} contains the complete
baseline table and results across corruption strengths.

For Random Metric on $SO(3)$, local-geometry and path-length distortion
have identical summary statistics at the reported precision. They are
distinct metrics (Appendix~\ref{app:q1_details}); this numerical agreement
does not identify the two definitions.

\begin{table*}[t]
\centering
\small
\caption{Forward corruption at $t=1$, with intrinsic RMS displacement $0.30$ for every trajectory. Mean$\pm$std over 120 corrupted trajectories. We show the best-performing baseline and our kernel; Table~\ref{tab:cross_space_corruption_full} gives all five methods.}
\label{tab:cross_space_corruption}
\resizebox{\linewidth}{!}{%
\begin{tabular}{llccc}
\toprule
Space & Method & Local geom. $\downarrow$ & Roughness $\downarrow$ & Path-length dist. $\downarrow$ \\
\midrule
\multirow{2}{*}{$\mathbb{R}^2$} & Correlated Gaussian & $0.414\pm0.097$ & $0.0116\pm0.0051$ & $0.175\pm0.105$ \\
& \cellcolor{gray!20} Random Metric (Ours) & \cellcolor{gray!20} $\mathbf{0.329\pm0.099}$ 
& \cellcolor{gray!20} $\mathbf{0.0015\pm0.0010}$ & \cellcolor{gray!20} $\mathbf{0.120\pm0.077}$ \\
\midrule
\multirow{2}{*}{$S^2$} & Correlated Gaussian & $0.795\pm0.324$ & $0.1955\pm0.5566$ & $0.616\pm0.385$ \\
 & \cellcolor{gray!20} Random Metric (Ours) & \cellcolor{gray!20} $\mathbf{0.351\pm0.107}$ 
 & \cellcolor{gray!20} $\mathbf{0.0013\pm0.0010}$ & \cellcolor{gray!20} $\mathbf{0.308\pm0.144}$ \\
\midrule
\multirow{2}{*}{$SO(3)$} & Correlated Gaussian & $1.051\pm0.477$ & $0.4087\pm0.8123$ & $0.993\pm0.538$ \\
 & \cellcolor{gray!20} Random Metric (Ours) & \cellcolor{gray!20} $\mathbf{0.459\pm0.116}$ 
 & \cellcolor{gray!20} $\mathbf{0.0015\pm0.0013}$ & \cellcolor{gray!20} $\mathbf{0.459\pm0.116}$ \\
\bottomrule
\end{tabular}}
\end{table*}

\paragraph{Learned reverse generation (Q2).}
\label{sec:synthetic_reverse_generation}
We train the same time-conditioned residual denoiser on continuous three-mode
trajectory distributions in $\mathbb{R}^2$ and $SO(3)$, using five forward steps
with matched one-step RMS displacement. Recovery starts from held-out terminal
corruptions. Generation starts from a fitted terminal source, using the same
PCA--Gaussian-mixture family for every kernel
(Appendix~\ref{app:q2_details}).

Our kernel gives the lowest mean recovery RMS error and recovery
local-geometry distortion in both spaces (Table~\ref{tab:q2_reverse_generation}).
It also has the lowest mean SWD and MMD on $\mathbb R^2$.
On $SO(3)$, Random Metric has the lowest mean SWD ($0.370$), whereas IID
Gaussian has the lowest MMD ($0.0265$). Random Metric also gives the lowest mean generated
geometry distortion. The clearest Q2 benefits are recovery and geometric fidelity.

\begin{table*}[t]
\centering
\small
\caption{\rev{Learned reverse recovery and source-fitted generation on
$\mathbb R^2$ and $SO(3)$. All kernels use the same reverse-model architecture
and terminal-prior family. Entries are mean$\pm$standard deviation across
three runs. Lower is better for every metric.}}
\label{tab:q2_reverse_generation}

\resizebox{\linewidth}{!}{%
\begin{tabular}{llccccc}
\toprule
Space & Forward kernel & Recovery RMS & Recovery geom. & SWD & MMD & Gen. geom. \\
\midrule
\multirow{3}{*}{$\mathbb R^2$}
 & IID Gaussian & $0.084\pm0.006$ & $0.140\pm0.012$ & $1.917\pm0.135$ & $0.1818\pm0.0140$ & $0.093\pm0.007$ \\
 & Correlated Gaussian & $0.086\pm0.007$ & $0.080\pm0.008$ & $3.885\pm0.240$ & $0.2298\pm0.0180$ & $0.092\pm0.006$ \\
 & Random Metric (Ours) & $\mathbf{0.072\pm0.005}$ & $\mathbf{0.063\pm0.006}$ & $\mathbf{1.466\pm0.110}$ & $\mathbf{0.1475\pm0.0110}$ & $\mathbf{0.087\pm0.006}$ \\
\midrule
\multirow{3}{*}{$SO(3)$}
 & IID Gaussian & $0.083\pm0.006$ & $0.389\pm0.032$ & $0.380\pm0.026$ & $\mathbf{0.0265\pm0.0024}$ & $0.153\pm0.012$ \\
 & Correlated Gaussian & $0.083\pm0.005$ & $0.254\pm0.021$ & $0.375\pm0.025$ & $0.0308\pm0.0028$ & $0.108\pm0.008$ \\
 & Random Metric (Ours) & $\mathbf{0.063\pm0.004}$ & $\mathbf{0.082\pm0.007}$ & $\mathbf{0.370\pm0.024}$ & $0.0374\pm0.0031$ & $\mathbf{0.087\pm0.006}$ \\
\bottomrule
\end{tabular}}
\end{table*}

\subsection{Robot Imitation}
\label{sec:robot_imitation}


\begin{table}[t]
\centering
\small
\caption{\rev{Push-T comparison of corruption-based policy variants under the
common task protocol. Results are mean$\pm$standard deviation across three
runs. Source initialization follows each pipeline's formulation; the learned
source is part of GFC. These comparisons do not isolate corruption from
source-modeling capacity; see Appendix~\ref{app:robot_details}.}}
\label{tab:pusht_corruption_controlled}
\resizebox{\linewidth}{!}{%
\begin{tabular}{lcccc}
\toprule
Forward corruption & Avg. score $\uparrow$ & Max. score $\uparrow$ & Jerk $\downarrow$ & Chunk inc. $\downarrow$ \\
\midrule
IID Gaussian & $90.7\pm1.2$ & $92.8\pm1.0$ & $1.000\pm0.043$ & $1.000\pm0.039$ \\
Correlated Gaussian / GP & $91.9\pm1.1$ & $94.1\pm0.8$ & $0.816\pm0.035$ & $0.842\pm0.033$ \\
Smooth-field coordinate noise & $93.0\pm0.9$ & $95.3\pm0.7$ & $0.651\pm0.028$ & $0.713\pm0.027$ \\
Random Metric ($t$ only) & $94.6\pm0.8$ & $97.0\pm0.5$ & $0.684\pm0.030$ & $0.637\pm0.025$ \\
\cellcolor{gray!20} Full ($h+t$) & \cellcolor{gray!20} $\mathbf{96.2\pm0.6}$ & \cellcolor{gray!20} $\mathbf{98.6\pm0.3}$ 
& \cellcolor{gray!20} $\mathbf{0.512\pm0.024}$ & \cellcolor{gray!20} $\mathbf{0.486\pm0.021}$ \\
\bottomrule
\end{tabular}}
\end{table}

\begin{wraptable}{r}{0.55\textwidth}
    \centering
    \captionsetup{font=footnotesize,skip=4pt}
    \caption{\rev{State-input simulated Push-T scores
    (mean$\pm$std across three runs).
    Avg. and Max. are computed within each run before aggregation.
    These are continuous scores, not binary success rates.}}
    \label{tab:pusht_external}

    \setlength{\tabcolsep}{3pt}
    \renewcommand{\arraystretch}{1.12}
    \resizebox{\linewidth}{!}{%
    \begin{tabular}{lcc}
        \toprule
        Policy & Avg. score $\uparrow$ & Max. score $\uparrow$ \\
        \midrule
        Diffusion Policy (100 DDPM)
        & $90.7\pm1.2$ & $92.8\pm1.0$ \\
        Diffusion Policy (10 DDIM)
        & $81.4\pm1.8$ & $85.3\pm1.4$ \\
        Flow Matching Policy
        & $80.6\pm2.0$ & $82.6\pm1.7$ \\
        Streaming Flow Policy
        & $84.2\pm1.6$ & $87.0\pm1.3$ \\
        Ours
        & $\mathbf{96.2\pm0.6}$ & $\mathbf{98.6\pm0.3}$ \\
        \bottomrule
    \end{tabular}%
    }
\end{wraptable}

\paragraph{Push-T (Q3).}
\label{sec:q4_pusht}
The full GFC model achieves the highest average and maximum task scores,
$96.2$ and $98.6$, and the lowest jerk and chunk inconsistency
(Table~\ref{tab:pusht_corruption_controlled}).
Smooth-field coordinate noise has slightly lower jerk than
$t$ only ($0.651$ versus $0.684$), but lower task scores and
greater chunk inconsistency. These results suggest that improvements in policy performance cannot be attributed solely to increased action smoothness.
We also compare GFC against
Diffusion Policy (DP)~\citep{chi2023diffusion},
Flow Matching Policy (FMP)%
~\citep{zhang2025affordancebasedrobotmanipulationflow},
and Streaming Flow Policy (SFP)~\citep{jiang2025streaming},
using their official public codebases.
Table~\ref{tab:pusht_external} reports the state-input
Push-T scores, with GFC achieving the highest average
and maximum scores among the evaluated policies.
Our implementation requires $30.1$\,ms per action-generation call.
Additional details are provided in
Appendix~\ref{app:robot_details}.

\begin{table*}[t]
\centering
\small
\setlength{\tabcolsep}{4pt}
\caption{Success rates (\%) on RoboMimic and Adroit. Results are mean$\pm$std.}
\label{tab:robomimic_adroit_success}
\resizebox{\linewidth}{!}{%
\begin{tabular}{lccccccc}
\toprule
& \multicolumn{3}{c}{RoboMimic}
& \multicolumn{4}{c}{Adroit} \\
\cmidrule(lr){2-4}\cmidrule(lr){5-8}
Forward corruption
& Lift $\uparrow$
& Can $\uparrow$
& Square $\uparrow$
& Door $\uparrow$
& Pen $\uparrow$
& Hammer $\uparrow$
& Relocate $\uparrow$ \\
\midrule
IID Gaussian
& $96.0\pm1.2$ & $89.7\pm2.1$ & $71.3\pm3.2$
& $78.7\pm3.0$ & $72.0\pm3.5$ & $65.3\pm3.8$ & $58.7\pm4.0$ \\
Correlated Gaussian / GP
& $98.1\pm0.9$ & $91.5\pm1.9$ & $76.2\pm2.9$
& $83.0\pm2.6$ & $75.1\pm3.0$ & $70.8\pm3.4$ & $64.2\pm3.6$ \\
Smooth-field coordinate noise
& $97.8\pm0.9$ & $93.6\pm1.6$ & $78.4\pm2.7$
& $81.9\pm2.8$ & $\mathbf{84.1\pm2.3}$
& $72.4\pm3.1$ & $68.7\pm3.3$ \\
Random Metric ($t$ only)
& $98.5\pm0.7$ & $94.8\pm1.4$ & $85.1\pm2.1$
& $88.7\pm2.0$ & $81.9\pm2.5$ & $80.1\pm2.7$ & $76.8\pm2.8$ \\
\cellcolor{gray!20} Full ($h+t$)
& \cellcolor{gray!20} $\mathbf{98.8\pm0.6}$
& \cellcolor{gray!20} $\mathbf{96.2\pm1.1}$
& \cellcolor{gray!20} $\mathbf{86.4\pm2.2}$
& \cellcolor{gray!20} $\mathbf{91.0\pm1.7}$
& \cellcolor{gray!20} $83.5\pm2.2$
& \cellcolor{gray!20} $\mathbf{82.8\pm2.3}$
& \cellcolor{gray!20} $\mathbf{77.9\pm2.7}$ \\
\bottomrule
\end{tabular}}
\end{table*}

\paragraph{RoboMimic, Adroit (Q4) and Long-Horizon Navigation (Q5).}
\label{sec:q5_robomimic_adroit}
We choose three tasks from RoboMimic (Lift, Can, and Square)~\citep{mandlekar2021matterslearningofflinehuman} and four tasks from Adroit (Door, Pen,
Hammer, and Relocate)~\citep{rajeswaran2018learningcomplexdexterousmanipulation}.
\rev{The full GFC model achieves the highest mean success rate on six of the seven manipulation tasks.}
The smooth-field coordinate noise performs best on Pen (Table~\ref{tab:robomimic_adroit_success}). Full also gives the lowest benchmark-averaged jerk and chunk inconsistency
on both RoboMimic and Adroit
(Table~\ref{tab:robomimic_adroit_geometry} in appendix). 
We further evaluate the same five corruption mechanisms across three Maze2D layouts: U-Maze, Medium, and Large. We report goal success, path inefficiency on successful trajectories, invalid-trajectory rate, and action jerk. Full has the highest Medium success rate, the lowest path ratio, and the lowest invalid rate (Table~\ref{tab:maze_results}). The $t$-only variant has
the highest Large success rate, while smooth-field coordinate noise has the highest U-Maze success. Metric definitions are given in Appendix~\ref{app:maze_details}.

\begin{table*}[t]
\centering
\small
\setlength{\tabcolsep}{4pt}
\caption{Maze2D success and trajectory quality across three layouts. Results are mean$\pm$std.}
\label{tab:maze_results}
\resizebox{\linewidth}{!}{%
\begin{tabular}{lcccccc}
\toprule
Forward corruption
& U-Maze $\uparrow$
& Medium $\uparrow$
& Large $\uparrow$
& Path ratio $\downarrow$
& Invalid rate $\downarrow$
& Jerk $\downarrow$ \\
\midrule
IID Gaussian
& $84.3\pm2.8$ & $67.1\pm3.5$ & $44.8\pm4.0$
& $1.427\pm0.052$ & $21.6\pm2.4$ & $1.000\pm0.046$ \\
Correlated Gaussian / GP
& $92.0\pm2.1$ & $76.8\pm3.1$ & $62.7\pm3.5$
& $1.251\pm0.043$ & $12.7\pm1.9$ & $0.758\pm0.036$ \\
Smooth-field coordinate noise
& $\mathbf{96.2\pm1.1}$ & $82.5\pm2.6$ & $69.4\pm3.4$
& $1.184\pm0.034$ & $8.4\pm1.3$ & $0.438\pm0.023$ \\
Random Metric ($t$ only)
& $94.8\pm1.5$ & $89.1\pm2.0$ & $\mathbf{85.6\pm2.1}$
& $1.112\pm0.026$ & $3.4\pm0.8$ & $0.611\pm0.029$ \\
\cellcolor{gray!20} Full ($h+t$)
& \cellcolor{gray!20} $95.8\pm1.2$
& \cellcolor{gray!20} $\mathbf{92.9\pm1.6}$
& \cellcolor{gray!20} $83.8\pm2.3$
& \cellcolor{gray!20} $\mathbf{1.081\pm0.020}$
& \cellcolor{gray!20} $\mathbf{2.7\pm0.7}$
& \cellcolor{gray!20} $\mathbf{0.417\pm0.024}$ \\
\bottomrule
\end{tabular}}
\end{table*}

\subsection{Real-world Experiments}
\label{sec:Q7real}

\begin{wrapfigure}{r}{0.42\columnwidth}
    \centering
    \includegraphics[width=0.48\linewidth]{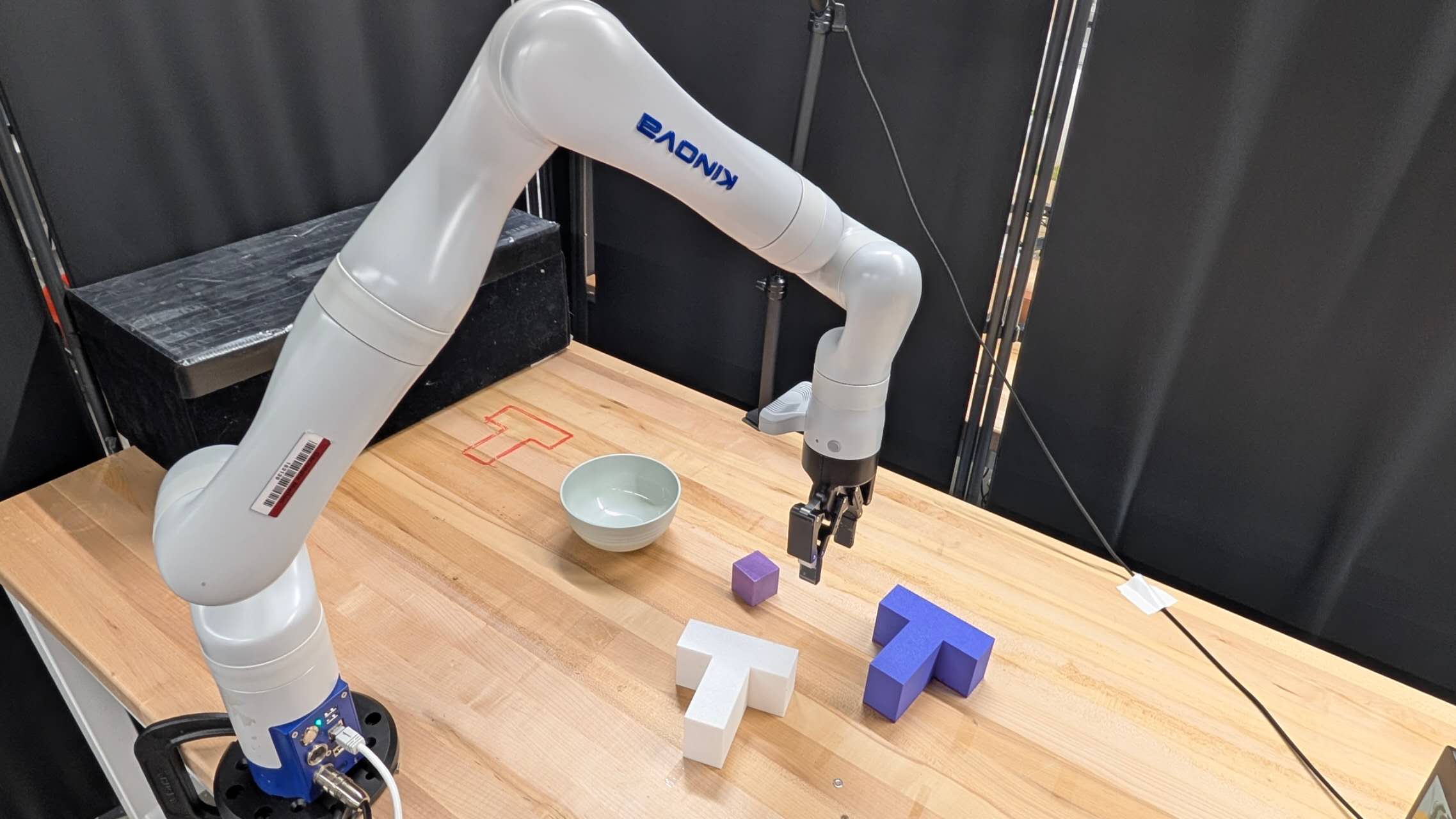}
    \hfill
    \includegraphics[width=0.48\linewidth]{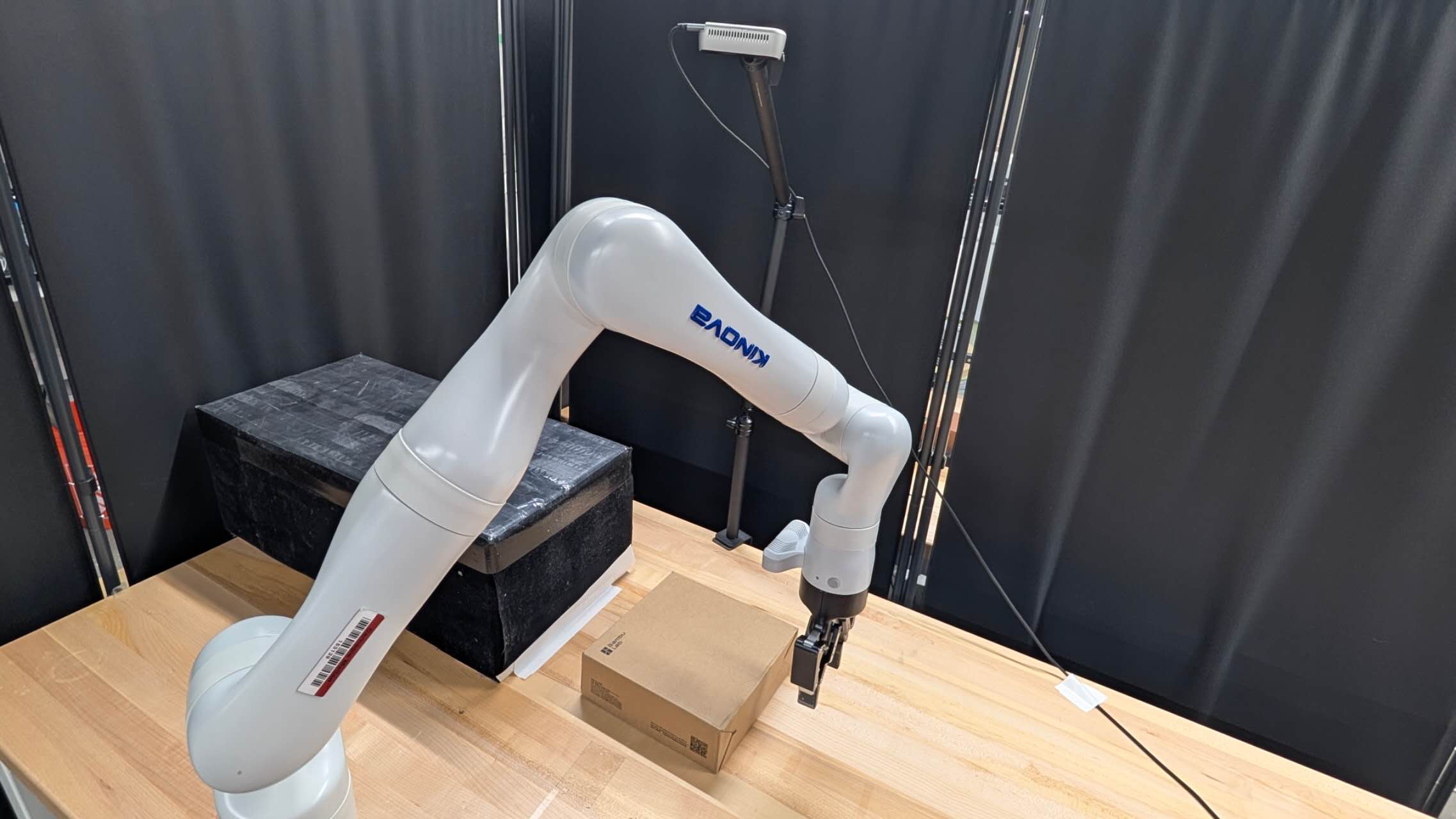}
    \vspace{-3pt}
    \caption{Real-robot task setups. T-block pushing (left) and box uprighting (right).}
    \label{fig:real_tasks}
\end{wrapfigure}

We evaluate GFC and Diffusion Policy~\citep{chi2023diffusion}
on two tabletop manipulation tasks using a Kinova Gen3 arm equipped with an Intel RealSense D435 camera (Figure~\ref{fig:real_tasks}).
\textbf{T-block pushing} requires moving a T-shaped block to a marked target while avoiding obstacles, with varying initial positions of the block and obstacles.
Its difficulty increases across three configurations: an
unobstructed route, a bowl obstacle, and a bowl plus an additional object.
\textbf{Box uprighting} requires turning a flat cardboard box upright through out-of-plane object rotation.
Both tasks require more than locally smooth actions: successive action chunks must maintain coherent trajectory structure across repeated replanning, supporting a consistent
route around obstacles or coordinated motion throughout object reorientation.
\rev{We collect 200 demonstrations for T-block pushing and 100 demonstrations
for box uprighting, and evaluate each policy over 100 trials per task.}
GFC succeeds in 20/20, 35/40, and 32/40 Push-T trials across the three configurations (87/100 overall); Diffusion Policy succeeds in 2/20 trials in the easiest setting and none in the other two. On box uprighting, GFC succeeds in 75/100 trials, compared with 0/100 for Diffusion Policy.

Pushing succeeds only when the block reaches the prescribed final alignment;
box uprighting requires a stable upright configuration. Partial progress does
not count as task completion. Appendix~\ref{app:real_details} specifies the
DP training and checkpoint-selection procedure, conditional source, and
configuration-specific trial counts. The results characterize these
experimental protocols and are not a reproduction of the original DP
real-world Push-T benchmark.

\section{Conclusion, Limitations and Broader Impact}
\label{sec:conclusion}

We presented GFC, a geometry-first forward process for generative imitation
learning. It learns a trajectory metric from cross-segment predictive
responses and corrupts trajectories through random metric deformations,
without an additional coordinate-noise draw. We derived pathwise bounds on
trajectory motion and predictive response, and stated the conditions needed
for reverse generation. Experiments across synthetic geometries, manipulation,
navigation, and real robots show improved trajectory fidelity and policy
performance.

However, our current implementation of GFC requires a learned terminal source in addition to the reverse policy. This staged pipeline adds training
cost and depends on the accuracy of the learned geometry and source.
The reconstruction objective alone does not guarantee distributional
matching. 
Comparisons between complete policy pipelines demonstrate performance under the reported experimental protocols; isolating gains due to corruption requires controlling source-modeling capacity as well.

\paragraph{Broader Impact.} On the robotics side, improved trajectory fidelity, lower jerk, and greater consistency between action chunks may contribute to more stable robot execution and reduce mechanical stress on the hardware. More broadly, incorporating learned geometric structure into the corruption process may benefit generative modeling of other structured sequential data, far beyond the scope of robotics.





\clearpage

\bibliography{iclr2027_conference}
\bibliographystyle{iclr2027_conference}

\clearpage

\appendix

\section{Use of AI Assistance}
Generative AI tools were used to assist with manuscript editing and polishing, the retrieval and discovery of related literature, and coding support. All AI-assisted code was reviewed, edited, and validated by the authors. Generative AI tools were not used to develop the core methodology or algorithms, formulate theoretical results, conduct experiments, or generate experimental results. The authors reviewed all AI-assisted content and take full responsibility for the final content of this work.

\section{Notation}
\label{sec:notations}

\begin{table}[t]
\centering
\small
\caption{Summary of the main notation used in GFC.}
\label{tab:notation}
\resizebox{\linewidth}{!}{%
\begin{tabular}{llll}
\toprule
Notation & Description & Notation & Description \\
\midrule

\multicolumn{4}{l}{\textit{Base Trajectory Geometry}} \\
$\mathcal P$ & Pose manifold $\mathrm{SE}(3)$
& $\mathcal M$ & Trajectory manifold $\mathrm{SE}(3)^{H+1}$ \\

$\tau$ & Robot trajectory
& $x_h$ & Pose at horizon index $h$ \\

$H$ & Trajectory horizon
& $\Xi,\Upsilon$ & Trajectory tangent vectors \\

$\xi_h,\zeta_h$ & Pose tangent vectors
& $W$ & Positive-definite pose weighting matrix \\

$g_x^{\mathcal P}$ & Pose Riemannian metric
& $g_\tau^{\mathcal M}$ & Base trajectory metric \\

$\widetilde{\xi}_h$ & Left-trivialized tangent
& $D_h^{\mathrm{LT}}$ & Temporal difference operator \\

$\lambda$ & Temporal coupling weight
& $\Delta t$ & Physical sampling interval \\

\midrule
\multicolumn{4}{l}{\textit{Random Metric Kernel}} \\

$t$ & Corruption time
& $K$ & Number of corruption steps \\

$t_k,s_k$ & Step time and evaluation time
& $\varepsilon_t$ & Noise magnitude \\

$\mathcal G^{\mathcal M}$ & Space of Riemannian metrics
& $\Phi_{\varepsilon}$ & Metric-deformation operator \\

$Z^\omega,\mathcal Z$ & Random input and noise space
& $S_\tau^\omega$ & Random self-adjoint field \\

$\widetilde g_{t,\tau}^{\omega}$ & Randomly deformed metric
& $\varphi_t^\omega$ & Metric-deformation energy \\

$\|\cdot\|_{\mathrm{HS}}$ & Hilbert--Schmidt norm
& $V_t^\omega$ & Metric-gradient vector field \\

$\gamma_t^\omega(\nu)$ & Internal integral curve
& $F_t^{\widetilde g}$ & Forward trajectory update map \\

$K_t^{\widetilde g}$ & Stochastic transition kernel
& $\omega$ & Random-field realization \\

\midrule
\multicolumn{4}{l}{\textit{Horizon Refinement}} \\

$\mathcal B$ & Collection of horizon blocks
& $B,\bar B$ & Held-out and visible blocks \\

$q_{\phi,t}^{B}$ & Conditional density predictor
& $\phi$ & Predictor parameters \\

$\mathcal D_{\mathrm{ref}}$ & Reference corruption distribution
& $\mathcal L_{\mathrm{resp}}$ & Predictor training loss \\

$b_m$ & Temporal basis function
& $c_{j,m}$ & Structured probe coefficient \\

$\Xi_\tau^{(j)}$ & Structured tangent probe
& $\delta$ & Probe perturbation scale \\

$r_j^\delta(t,\tau)$ & Predictive KL response
& $\mathcal H_{t,\tau}$ & Pullback Fisher tensor \\

$L_\psi$ & Low-rank response factor
& $R_\psi$ & Response operator \\

$\psi$ & Metric model parameters
& $\mathcal L_{\mathrm{met}}$ & Metric fitting loss \\

$\alpha$ & Metric refinement strength
& $g_{\psi,t,\tau}^{\mathcal M}$ & Response-refined metric \\

\midrule
\multicolumn{4}{l}{\textit{Forward and Reverse Learning}} \\

$\rho_m$ & Smooth scalar field function
& $B_m$ & Self-adjoint operator basis \\

$z_m$ & Gaussian field coefficient
& $\tau_{t_k}$ & Corrupted trajectory at step $k$ \\

$K_k^\psi$ & Forward transition kernel
& $c$ & Task condition \\

$p_{\mathrm{data}}(\cdot\mid c)$ & Demonstration distribution
& $p_T^\psi(\cdot\mid c)$ & Forward terminal distribution \\

\rev{$r_\eta(\cdot\mid c)$} & \rev{Conditional terminal source} & \rev{$\eta$} & \rev{Source parameters} \\
\rev{$\mathcal L_{\mathrm{source}}$} & \rev{Conditional source NLL} & \rev{$d_\theta$} & \rev{Residual reverse predictor} \\
\rev{$\mathbf x_k\in\mathbb R^D$} & \rev{Normalized chunk at corruption step $k$} & \rev{$D$} & \rev{Flattened chunk dimension} \\
\rev{$\mathcal L_{\mathrm{rev}}$} & \rev{Residual regression loss} & \rev{$F_{\theta,k}$} & \rev{Residual reverse update} \\
\rev{$\epsilon_k(c)$} & \rev{Population reconstruction error} & \rev{$r_\eta,p_T^\psi$} & \rev{Fitted source and target terminal law} \\

\bottomrule
\end{tabular}}
\end{table}

\paragraph{Action trajectories and two time axes.}
Let $\mathcal P$ be a $d$-dimensional action manifold and
$\mathcal M=\mathcal P^{H+1}$ the ambient trajectory manifold.
A trajectory contains $H+1$ actions indexed from $0$ to $H$:
\begin{equation}
A_{t,h}\in\mathcal P,
\qquad
\tau_t=(A_{t,0},\ldots,A_{t,H})\in\mathcal M.
\label{eq:two_axis_notation}
\end{equation}
Here $h$ indexes the physical action horizon, while $t\in[0,1]$
indexes forward noising time.
We denote the forward marginal by $p_t(\cdot\mid c)$, with
$p_0(\cdot\mid c)=p_{\mathrm{data}}(\cdot\mid c)$,
where $c$ is an optional observation or language condition.
Reverse generation starts from a source matched to the terminal
law $p_1(\cdot\mid c)$.
At fixed $t$, we write $x_h=A_{t,h}$ and
$\tau=(x_0,\ldots,x_H)$.
The manifold $\mathcal M$ specifies the action representation;
it is not an estimated low-dimensional support of demonstrations.

\paragraph{Tangent vectors and trajectory metrics.}
A trajectory tangent is
$\Xi=(\xi_0,\ldots,\xi_H)\in T_\tau\mathcal M$,
where $\xi_h\in T_{x_h}\mathcal P$.
\rev{We write $\Upsilon=(\zeta_0,\ldots,\zeta_H)$ for a second tangent.
The base trajectory metric is $g_\tau^{\mathcal M}$,
and its learned refinement is $g_{\psi,t,\tau}^{\mathcal M}$.
The symbol $\psi$ is reserved for metric-model parameters;
$\zeta_h$ denotes a tangent component.}
The notation $\widetilde g_{t,\tau}^{\omega}$ is reserved
for its random deformation, where $\omega$ indexes a
random-field realization.
Thus, $\bar g_{t,\tau}=g_{\psi,t,\tau}^{\mathcal M}$
in the full method.

\paragraph{Metric-dependent operators.}
For a metric $g$, the tangent norm is
$\|\Xi\|_g=\sqrt{g(\Xi,\Xi)}$.
The metric gradient of a scalar function $f$ is defined by
\begin{equation}
g_\tau\bigl(\operatorname{grad}_g f(\tau),\Xi\bigr)
=
\mathrm{d}f_\tau[\Xi],
\qquad
\Xi\in T_\tau\mathcal M.
\end{equation}
We use $\|\cdot\|_{\mathrm{HS},g}$ and
$\|\cdot\|_{\mathrm{op},g}$ for the Hilbert--Schmidt and
operator norms induced by $g$.
The superscript $\star$ denotes the adjoint under the
specified inner products.
In $R_\psi=L_\psi L_\psi^\star$, the trajectory-space
inner product is the base metric $g^{\mathcal M}$;
self-adjointness of $S_t^\omega$ is instead defined
under the kernel metric $\bar g_t$.
We distinguish the manifold exponential
$\operatorname{Exp}_\tau^{\mathcal M}$ from the operator
exponential $e^S$.
Unless otherwise specified,
$\operatorname{Exp}^{\mathcal M}$ uses the base metric.

\paragraph{Cross-segment response geometry.}
A block $B\in\mathcal B$ is a subset of action indices,
and $\bar B$ denotes its complement.
The predictor $q_{\phi,t}^{B}$ models the held-out block
using the visible trajectory segments at noise level $t$.
Its parameters $\phi$ are frozen before fitting the
response operator $R_\psi$.
We use $\Xi_\tau^{(j)}$, $j=1,\ldots,J$, for structured
tangent probes and $\delta>0$ for their perturbation scale.
The weight $\alpha\geq0$ controls the contribution of
the response operator to the refined metric.

\paragraph{Forward steps and internal flow.}
The discrete forward chain uses
$0=t_0<\cdots<t_K=1$.
For transition $k$, the kernel is evaluated at
$s_k=t_{k+1}$ and uses a fresh realization $\omega_k$.
The internal path $\gamma_k(\nu)$ satisfies
$\gamma_k(0)=\tau_{t_k}$ and
$\gamma_k(1)=\tau_{t_{k+1}}$,
where $\nu\in[0,1]$ parameterizes the flow within one
transition.
Both $s_k$ and $\omega_k$ remain fixed during this flow,
while the metric and operator field are evaluated at
the evolving state $\gamma_k(\nu)$.
The variable $\nu$ is distinct from both the action
index $h$ and the forward time $t$.

\section{Primer on Riemannian Geometry}
\label{app:riemannian_primer}

This appendix summarizes the geometric concepts used in the
main text. It is intended as a self-contained reference rather than a complete
introduction to differential geometry. We review smooth manifolds, tangent
spaces, Riemannian metrics, geodesics, exponential and logarithmic maps, the
space of Riemannian metrics, and product geometry for trajectories. We follow
standard conventions in Riemannian geometry; see~\citet{pennec2006intrinsic}.

\subsection{Smooth Manifolds}
\label{app:primer_manifold}

A $d$-dimensional smooth manifold $\mathcal N$ is a space that is locally
equivalent to $\mathbb R^d$. For each point $x\in\mathcal N$, there is an open
neighborhood $U\subset\mathcal N$ and a coordinate chart
\begin{equation}
    \varphi:U\rightarrow \varphi(U)\subset\mathbb R^d.
\end{equation}
An atlas is a collection of such charts covering $\mathcal N$. The manifold is
smooth when the transition maps between overlapping charts are smooth. A chart
assigns coordinates to points locally, but the manifold and its geometric
objects are independent of the chosen coordinates.

Euclidean space $\mathbb R^d$ is a smooth manifold. Other common examples are
the sphere $\mathbb S^d$, the rotation group $\mathrm{SO}(d)$, and the
rigid-transformation group $\mathrm{SE}(d)$. These spaces can be represented in
ambient Euclidean coordinates, but their intrinsic dimensions and admissible
motions are determined by the manifolds themselves.

A smooth manifold specifies the underlying space but does not, by itself,
define lengths, angles, or distances. These quantities require an additional
geometric structure: a Riemannian metric.

\subsection{Tangent Spaces and Tangent Vectors}
\label{app:primer_tangent}

Although a manifold may be globally nonlinear, its infinitesimal structure at
a point is linear. The tangent space at $x\in\mathcal N$, denoted by
$T_x\mathcal N$, is a $d$-dimensional vector space containing the possible
infinitesimal directions at $x$. A tangent vector $v\in T_x\mathcal N$ can be
represented as the velocity of a smooth curve
$\gamma:(-\epsilon,\epsilon)\rightarrow\mathcal N$ with $\gamma(0)=x$:
\begin{equation}
    v=\dot\gamma(0).
\end{equation}
Curves that have the same velocity in one, and hence every, local chart
represent the same tangent vector.

The tangent bundle is the disjoint union of all tangent spaces,
\begin{equation}
    T\mathcal N
    =
    \bigsqcup_{x\in\mathcal N}T_x\mathcal N.
\end{equation}
It is itself a smooth manifold of dimension $2d$. A smooth vector field assigns
a tangent vector $V(x)\in T_x\mathcal N$ to every point $x$.

For a smooth map $F:\mathcal N\rightarrow\mathcal Q$, its differential at
$x$ is the linear map
\begin{equation}
    \mathrm dF_x:T_x\mathcal N\rightarrow T_{F(x)}\mathcal Q.
\end{equation}
It describes the first-order response of $F$ to a tangent perturbation. In
Euclidean space, $\mathrm dF_x$ is represented by the usual Jacobian.

All tangent spaces of $\mathbb R^d$ can be canonically identified with
$\mathbb R^d$. On a general manifold, however, $T_x\mathcal N$ and
$T_y\mathcal N$ are different vector spaces when $x\neq y$. Their vectors
cannot be subtracted or compared directly without an identification such as a
coordinate trivialization or parallel transport.

\subsection{Riemannian Metrics}
\label{app:primer_metric}

A Riemannian metric $g$ is a smoothly varying inner product on the tangent
spaces of $\mathcal N$. At each point $x\in\mathcal N$, it assigns a symmetric,
positive-definite bilinear form
\begin{equation}
    g_x:T_x\mathcal N\times T_x\mathcal N\rightarrow\mathbb R.
\end{equation}
For $u,v\in T_x\mathcal N$, the induced norm is
\begin{equation}
    \lVert v\rVert_{g_x}=\sqrt{g_x(v,v)},
\end{equation}
and the angle between two nonzero vectors satisfies
\begin{equation}
    \cos\theta
    =
    \frac{g_x(u,v)}{
        \lVert u\rVert_{g_x}\lVert v\rVert_{g_x}}.
\end{equation}
The pair $(\mathcal N,g)$ is called a Riemannian manifold.

The metric determines the local cost of motion. If two directions have
different metric norms, equal coordinate displacements along those directions
have different geometric magnitudes. Two metrics can therefore define
different geometries on the same underlying manifold.

\subsection{Local Matrix Representation of a Metric}
\label{app:primer_metric_matrix}

Let $(x^1,\ldots,x^d)$ be local coordinates and let
$\{\partial_1,\ldots,\partial_d\}$ be the associated coordinate basis of
$T_x\mathcal N$. The metric coefficients are
\begin{equation}
    G_{ij}(x)=g_x(\partial_i,\partial_j).
\end{equation}
They form a symmetric positive-definite matrix
\begin{equation}
    G(x)\in\mathbb S_{++}^d.
\end{equation}
If $u$ and $v$ denote the coordinate vectors of two tangent vectors, then
\begin{equation}
    g_x(u,v)=u^\top G(x)v,
    \qquad
    \lVert v\rVert_{g_x}^2=v^\top G(x)v.
\end{equation}
The Euclidean metric is the special case $G(x)=I$. A spatially varying matrix
field $G(x)$ defines a nonuniform geometry in which the same coordinate
increment may have different magnitudes at different points.

The matrix $G(x)$ is a coordinate representation, not the metric itself. Under
a change of coordinates, both tangent-vector coordinates and $G(x)$ transform
so that the scalar $g_x(u,v)$ remains unchanged. This invariance distinguishes
the intrinsic metric from any particular matrix representation.

\subsection{Curves, Length, and Geodesic Distance}
\label{app:primer_geodesic}

A smooth curve is a map $\gamma:[0,1]\rightarrow\mathcal N$ with velocity
$\dot\gamma(s)\in T_{\gamma(s)}\mathcal N$. Its Riemannian length is
\begin{equation}
    L_g(\gamma)
    =
    \int_0^1
    \lVert\dot\gamma(s)\rVert_{g_{\gamma(s)}}\,\mathrm ds.
\end{equation}
In local coordinates,
\begin{equation}
    L_g(\gamma)
    =
    \int_0^1
    \sqrt{
        \dot\gamma(s)^\top
        G(\gamma(s))
        \dot\gamma(s)
    }\,\mathrm ds.
\end{equation}
The Riemannian distance between $x,y\in\mathcal N$ is the infimum of the
lengths of all piecewise smooth curves joining them:
\begin{equation}
    d_g(x,y)
    =
    \inf_{\substack{\gamma(0)=x\\\gamma(1)=y}}
    L_g(\gamma).
\end{equation}

The metric also determines a unique torsion-free, metric-compatible connection,
called the Levi--Civita connection and denoted by $\nabla$. A geodesic satisfies
\begin{equation}
    \nabla_{\dot\gamma}\dot\gamma=0.
\end{equation}
It has zero covariant acceleration. Geodesics are locally length minimizing,
although a geodesic need not be globally shortest after it passes a cut point.
Changing $g$ can change both the length of a fixed curve and the geodesics
between fixed endpoints.

\subsection{Exponential and Logarithmic Maps}
\label{app:primer_exp_log}

Let $\gamma_v$ be the geodesic satisfying $\gamma_v(0)=x$ and
$\dot\gamma_v(0)=v$. The exponential map at $x$ is defined by
\begin{equation}
    \operatorname{Exp}_x(v)=\gamma_v(1)
\end{equation}
for every $v$ for which $\gamma_v$ exists on $[0,1]$. Thus,
\begin{equation}
    \operatorname{Exp}_x:\mathcal D_x\subseteq T_x\mathcal N
    \rightarrow\mathcal N.
\end{equation}
If $(\mathcal N,g)$ is geodesically complete, then
$\mathcal D_x=T_x\mathcal N$ for every $x$.

Within a normal neighborhood of $x$, $\operatorname{Exp}_x$ is invertible. Its
local inverse is the logarithmic map
\begin{equation}
    \operatorname{Log}_x(y)
    =
    \operatorname{Exp}_x^{-1}(y)
    \in T_x\mathcal N.
\end{equation}
When the minimizing geodesic from $x$ to $y$ is unique,
\begin{equation}
    d_g(x,y)=\lVert\operatorname{Log}_x(y)\rVert_{g_x}.
\end{equation}
Outside such a neighborhood, the logarithmic map may be multivalued or
undefined because several minimizing geodesics may connect the same points.

For the standard Euclidean metric,
\begin{equation}
    \operatorname{Exp}_x(v)=x+v,
    \qquad
    \operatorname{Log}_x(y)=y-x.
\end{equation}

\subsection{Riemannian Gradients and Parallel Transport}
\label{app:primer_grad_transport}

For a smooth scalar function $f:\mathcal N\rightarrow\mathbb R$, the
Riemannian gradient $\operatorname{grad}_g f(x)\in T_x\mathcal N$ is defined by
\begin{equation}
    g_x\!\left(\operatorname{grad}_g f(x),v\right)
    =
    \mathrm df_x[v],
    \qquad
    \forall v\in T_x\mathcal N.
\end{equation}
In local coordinates, if $\nabla f(x)$ is the ordinary coordinate gradient,
then
\begin{equation}
    \operatorname{grad}_g f(x)
    =
    G(x)^{-1}\nabla f(x).
\end{equation}
The metric therefore converts the differential, which is a covector, into a
tangent vector and determines the direction of steepest ascent.

Parallel transport provides an intrinsic way to compare tangent vectors at
different points along a curve. A vector field $V(s)\in T_{\gamma(s)}\mathcal N$
is parallel along $\gamma$ when
\begin{equation}
    \nabla_{\dot\gamma(s)}V(s)=0.
\end{equation}
Parallel transport preserves inner products and norms under $g$. Its result can
depend on the chosen path when the manifold is curved.

\subsection{The Space of Riemannian Metrics}
\label{app:primer_met_space}

For a fixed smooth manifold $\mathcal N$, the collection of smooth Riemannian
metrics is denoted by
\begin{equation}
    \operatorname{Met}(\mathcal N)
    =
    \left\{
        g\in\Gamma\!\left(S^2T^*\mathcal N\right)
        :
        g_x\succ0\ \text{for every }x\in\mathcal N
    \right\}.
\end{equation}
Here, $T^*\mathcal N$ is the cotangent bundle,
$S^2T^*\mathcal N$ is the bundle of symmetric covariant $2$-tensors, and
$\Gamma(S^2T^*\mathcal N)$ denotes its smooth sections. Equivalently, each
$g\in\operatorname{Met}(\mathcal N)$ assigns a smoothly varying
positive-definite bilinear form to the tangent spaces of $\mathcal N$.

In a coordinate chart, a metric may be represented as a smooth field
\begin{equation}
    x\longmapsto G(x)\in\mathbb S_{++}^d.
\end{equation}
Accordingly, $\operatorname{Met}(\mathcal N)$ can be viewed as a cone inside
the vector space of smooth symmetric $2$-tensor fields. The notation separates
the choice of a metric from the underlying manifold: $g$ and $\widetilde g$ may
belong to $\operatorname{Met}(\mathcal N)$ while assigning different lengths,
angles, and geodesics to the same points.

\subsection{Product Manifolds and Trajectory Geometry}
\label{app:primer_trajectory}

Let $\mathcal P$ be the manifold of an individual state or action. A discrete
trajectory with horizon $H$ is
\begin{equation}
    \tau=(x_0,\ldots,x_H),
    \qquad x_h\in\mathcal P.
\end{equation}
It is a point on the product manifold
\begin{equation}
    \mathcal M
    =
    \mathcal P^{H+1}
    =
    \underbrace{\mathcal P\times\cdots\times\mathcal P}_{H+1\ \text{factors}}.
\end{equation}
Its tangent space is the direct sum
\begin{equation}
    T_\tau\mathcal M
    \cong
    T_{x_0}\mathcal P\oplus\cdots\oplus T_{x_H}\mathcal P.
\end{equation}
Thus, a tangent perturbation of the full trajectory has the form
\begin{equation}
    \Xi=(\xi_0,\ldots,\xi_H),
    \qquad \xi_h\in T_{x_h}\mathcal P.
\end{equation}

Given pointwise metrics $g^{\mathcal P}_{x_h}$, the canonical product metric is
\begin{equation}
    g^{\mathrm{prod}}_\tau(\Xi,\Upsilon)
    =
    \sum_{h=0}^{H}
    g^{\mathcal P}_{x_h}(\xi_h,\zeta_h).
\end{equation}
This metric is block diagonal and treats horizon positions independently. A
more general metric on $\mathcal M$ may also include cross-position terms. In a
local chart or a chosen trivialization, its matrix representation can contain
off-diagonal blocks that couple perturbations at different horizon positions.
Such a metric measures the geometry of an entire trajectory rather than a set
of unrelated points.

\subsection{Riemannian Metrics and Covariance Matrices}
\label{app:primer_metric_covariance}

A Riemannian metric matrix and a covariance matrix may both be symmetric and
positive definite, but they play different roles. A covariance matrix
$\Sigma$ describes the second-order variation of a random vector; for example,
\begin{equation}
    \epsilon\sim\mathcal N(0,\Sigma).
\end{equation}
By contrast, a metric matrix $G(x)$ represents a bilinear form used to measure
tangent vectors:
\begin{equation}
    \lVert v\rVert_{g_x}^2=v^\top G(x)v.
\end{equation}
Changing $\Sigma$ changes a probability law, whereas changing $G$ changes the
notion of geometric magnitude, length, and distance.

The two objects are related in some constructions but should not be
identified. For example, the inverse covariance $\Sigma^{-1}$ defines the
Mahalanobis quadratic form
\begin{equation}
    \lVert v\rVert_{\Sigma^{-1}}^2
    =
    v^\top\Sigma^{-1}v,
\end{equation}
which can be interpreted as a constant metric in a fixed coordinate system.
More generally, covariance matrices and metric matrices obey different
coordinate-transformation rules: covariance acts on vectors, while a metric is
a covariant bilinear form. Their meaning is therefore determined by the role
they play, not by positive definiteness alone.

\clearpage

\section{Theoretical Guarantees, Proofs, and Scope}
\label{app:proofs}

\subsection{Properties of the random metric kernel}

\begin{proof}[Proof of Proposition~\ref{prop:Gradient under metric deformation}]
Using the self-adjointness of $S_\tau^\omega$ with respect to
$g_\tau^{\mathcal M}$, we have
\begin{align}
\tilde g_{t,\tau}^{\omega}(\Xi,\Upsilon)
&=
g_\tau^{\mathcal M}
\left(
e^{\varepsilon_t S_\tau^\omega}\Xi,\Upsilon
\right).
\end{align}
By the definition of the Riemannian gradient, for any
$\Xi\in T_\tau\mathcal M$,
\begin{align}
d\varphi_t^\omega[\Xi]
&=
\tilde g_{t,\tau}^{\omega}(V_t^\omega,\Xi)
=
g_\tau^{\mathcal M}
\left(
e^{\varepsilon_t S_\tau^\omega}V_t^\omega,\Xi
\right)
=
g_\tau^{\mathcal M}
\left(
\operatorname{grad}_{g_\tau^{\mathcal M}}
\varphi_t^\omega,\Xi
\right).
\end{align}
Since $g_\tau^{\mathcal M}$ is nondegenerate,
\begin{align}
V_t^\omega
&=
e^{-\varepsilon_t S_\tau^\omega}
\operatorname{grad}_{g_\tau^{\mathcal M}}
\varphi_t^\omega.
\end{align}
\end{proof}

Smoothness of the vector field gives local existence and uniqueness. A
sufficient condition for existence on the full unit interval is bounded
speed in a complete reference Riemannian metric. More general linear-growth
conditions can also prevent escape in finite time. The kernel definition
assumes such existence; local Lipschitz continuity alone is insufficient on
a noncompact manifold.

\paragraph{Sampling self-adjoint fields.}

On $SE(3)^{H+1}$ or $\mathbb R^{d(H+1)}$, a global trivialized frame is
available. Let $G(t,\tau)$ be the matrix of the reference metric
$\bar g_{t,\tau}$ (the base or response-refined metric) in that frame.
For any smooth symmetric matrix field $E_m(t,\tau)$, the operator
represented by
\begin{equation}
 B_m(t,\tau)=G(t,\tau)^{-1/2}E_m(t,\tau)G(t,\tau)^{1/2}
 \label{eq:app_self_adjoint_construction}
\end{equation}
satisfies $G B_m=B_m^\top G$. This gives a concrete way to satisfy
Eq.~\ref{eq:field_self_adjoint} for either the base or refined metric.
The scalar fields $\rho_m$, symmetric fields $E_m$, and amplitude schedule
remain design choices. Spatially varying coefficients should be checked
for nonconstant deformation energy and non-explosion.

\subsection{Local KL response}
Fix $B,t,\tau$ and a tangent $\Xi$. Let
$f(s)=D_{\mathrm{KL}}(q_{\phi,t}^B(\cdot\mid\tau)
\|q_{\phi,t}^B(\cdot\mid\operatorname{Exp}_\tau^{\mathcal M}(s\Xi)))$.
Under the regularity conditions in the main text, normalization gives
$f(0)=f'(0)=0$ and
\[
 f''(0)=\mathbb E_{q_{\phi,t}^B(\cdot\mid\tau)}
 \big[(\mathrm d_\tau\log q_{\phi,t}^B[\Xi])^2\big].
\]
Thus $f(\delta)+f(-\delta)=\delta^2 f''(0)+o(\delta^2)$.
Averaging over $B$ and dividing by $\delta^2$ proves
Eq.~\ref{eq:response_metric_limit}. The zero first derivative makes
the second-order term independent of the acceleration of the chosen curve.

\subsection{Response stability under metric corruption}
\label{app:h_response_theory}

We analyze one continuous internal update at a fixed noising time $t$.
Using the same predictive laws and reference measures as above, define
\begin{equation}
 \operatorname{Hel}_{t,\mathcal B}^2(\tau,\rho)
 =\frac1{2|\mathcal B|}\sum_{B\in\mathcal B}
 \int\!\left(
 \sqrt{q_{\phi,t}^B(z_B\mid\tau)}-
 \sqrt{q_{\phi,t}^B(z_B\mid\rho)}\right)^2\mathrm d\mu_B(z_B).
 \label{eq:h_theory_hellinger}
\end{equation}
This is the averaged squared Hellinger distance between the predicted
distributions. The following subsections provide the proofs and discuss extensions
and limitations of these guarantees.

\begin{proposition}[Finite-step motion--response budget]
\label{prop:h_response_budget}
Assume the square-root density maps are continuously differentiable in
$L^2(\mu_B)$ and $\mathcal H_{t,\rho}$ is finite along the path.
For $\alpha>0$, let
\begin{equation}
 g_{\alpha,t,\rho}
 =g_\rho^{\mathcal M}+\alpha\mathcal H_{t,\rho}.
 \label{eq:h_theory_ideal_metric}
\end{equation}
Assume this is a smooth metric on a neighborhood of the path. Use it as
$\bar g_t$ in Eqs.~\ref{eq:noise_metric}--\ref{eq:gradient_flow}, with
a smooth field self-adjoint under this same metric. Suppose the flow
$\gamma$ exists on $[0,1]$, with $\gamma(0)=\tau$ and
$\gamma(1)=\tau^+$. Define
\begin{equation}
 \begin{aligned}
 m_{t,\omega}(\gamma)
 &=\sup_{\nu\in[0,1]}
 \|\varepsilon(t)S_t^\omega(\gamma(\nu))\|_{\mathrm{op},g_{\alpha,t,\gamma(\nu)}}<\infty,\\
 \Delta\varphi_{t,\omega}
 &=\varphi_t^\omega(\tau^+)-\varphi_t^\omega(\tau),\qquad
 \mathcal E_{\mathcal M}(\gamma)
 =\int_0^1 g_{\gamma(\nu)}^{\mathcal M}(\dot\gamma,\dot\gamma)\,\mathrm d\nu.
 \end{aligned}
 \label{eq:h_theory_distortion_energy}
\end{equation}
Then
\begin{equation}
 \boxed{\mathcal E_{\mathcal M}(\gamma)
 +8\alpha\operatorname{Hel}_{t,\mathcal B}^2(\tau,\tau^+)
 \le e^{m_{t,\omega}(\gamma)}\Delta\varphi_{t,\omega}.}
 \label{eq:h_theory_budget}
\end{equation}
In particular, the base-metric distance satisfies
$d_{\mathcal M}^2(\tau,\tau^+)\le\mathcal E_{\mathcal M}(\gamma)$,
and the response is bounded by
$e^{m_{t,\omega}(\gamma)}\Delta\varphi_{t,\omega}/(8\alpha)$.
\end{proposition}

The bound links a complete metric-induced update to its predictive response.
Both the distortion and energy increment can depend on $\alpha$, so it does
not imply monotone improvement as $\alpha$ increases.

\begin{corollary}[Learned response geometry]
\label{cor:learned_response_budget}
For $\alpha>0$, set $\widehat{\mathcal H}_{t,\rho}(\Xi,\Upsilon)
=g_\rho^{\mathcal M}(R_\psi(t,\rho)\Xi,\Upsilon)$ and
$\widehat g_{\alpha,t,\rho}=g_\rho^{\mathcal M}
+\alpha\widehat{\mathcal H}_{t,\rho}$.
Construct $\widehat{\widetilde g}_t^\omega$,
$\widehat\varphi_t^\omega$, and the flow $\widehat\gamma$ using
this metric in Eqs.~\ref{eq:noise_metric}--\ref{eq:gradient_flow}.
The sampled field must be self-adjoint under $\widehat g_\alpha$.
Define $\widehat m_{t,\omega}$ and
$\Delta\widehat\varphi_{t,\omega}$ by
Eq.~\ref{eq:h_theory_distortion_energy} for this flow and metric.
If, along the path,
\begin{equation}
 \mathcal H_{t,\rho}(\Xi,\Xi)
 \le\widehat{\mathcal H}_{t,\rho}(\Xi,\Xi)
     +\eta g_\rho^{\mathcal M}(\Xi,\Xi),\qquad \eta\ge0,
 \label{eq:h_theory_fit_assumption}
\end{equation}
for all tangent directions, then
\begin{equation}
 \operatorname{Hel}_{t,\mathcal B}^2
 (\widehat\gamma(0),\widehat\gamma(1))
 \le\frac{e^{\widehat m_{t,\omega}}}{8}
 \max\{\alpha^{-1},\eta\}\,\Delta\widehat\varphi_{t,\omega}.
 \label{eq:h_theory_fit_error_bound}
\end{equation}
\end{corollary}

A small probe-fitting loss does not establish the one-sided spectral
assumption in Eq.~\ref{eq:h_theory_fit_assumption}.

\begin{proposition}[A case where updating geometry matters]
\label{prop:h_dynamic_geometry}
Consider one predictive law $q(z\mid x,y)=\mathcal N(z;x^2,1)$ on
$\mathbb R^2$ with base metric $I$. Its response metric is
$g_\alpha=\operatorname{diag}(1+4\alpha x^2,1)$.
There exists a smooth Gaussian-coefficient field of the form
\ref{eq:random_field_expansion_t}, self-adjoint under all these metrics,
such that the update from $(0,0)$ satisfies, almost surely,
\begin{equation}
 \operatorname{Hel}_{q}^2\big((0,0),(x_\alpha(1),y(1))\big)
 =\Theta(\alpha^{-4/3}),\qquad\alpha\to\infty,
 \label{eq:h_theory_dynamic_rate}
\end{equation}
while $y(1)>0$ is independent of $\alpha$. Here
$\operatorname{Hel}_{q}^2(a,b)=\frac12\int(\sqrt{q(z\mid a)}
-\sqrt{q(z\mid b)})^2\mathrm dz$.
Freezing the response tensor at the initial point instead gives a strictly
positive response change independent of $\alpha$.
\end{proposition}

This example shows that updating the response geometry can matter; it is
not a universal comparison with fixed metrics. These guarantees concern
the specified predictive laws and continuous internal flow. They do not
establish source matching, unbiased noise, or downstream task success.

\subsection{Finite-step motion--response budget}
For fixed $t$, define the Hilbert space
$\mathcal K=\bigoplus_{B\in\mathcal B}L^2(\mu_B)$ and the square-root map
\begin{equation}
 U_t(\tau)=\frac1{\sqrt{|\mathcal B|}}
 \big(\sqrt{q_{\phi,t}^B(\cdot\mid\tau)}\big)_{B\in\mathcal B}.
 \label{eq:h_proof_root_map}
\end{equation}
Then $\|U_t(\tau)\|_{\mathcal K}=1$ and
\begin{equation}
 \|\mathrm D U_t(\tau)[\Xi]\|_{\mathcal K}^2
 =\frac14\mathcal H_{t,\tau}(\Xi,\Xi),\qquad
 \operatorname{Hel}_{t,\mathcal B}^2(\tau,\rho)
 =\frac12\|U_t(\tau)-U_t(\rho)\|_{\mathcal K}^2.
 \label{eq:h_proof_root_derivative}
\end{equation}
The first identity follows by differentiating each square-root density.
The assumed $L^2$ differentiability justifies the Hilbert-space fundamental
theorem of calculus.

\begin{proof}[Proof of Proposition~\ref{prop:h_response_budget}]
For the path $\gamma$, Cauchy--Schwarz on the unit interval gives
\begin{equation}
 \begin{aligned}
 \operatorname{Hel}_{t,\mathcal B}^2(\gamma(0),\gamma(1))
 &=\frac12\left\|\int_0^1
 \mathrm DU_t(\gamma(\nu))[\dot\gamma(\nu)]\,\mathrm d\nu
 \right\|_{\mathcal K}^2\\
 &\le\frac18\int_0^1
 \mathcal H_{t,\gamma(\nu)}(\dot\gamma,\dot\gamma)\,\mathrm d\nu.
 \end{aligned}
 \label{eq:h_proof_path_bound}
\end{equation}
Write $m=m_{t,\omega}(\gamma)$. Self-adjointness and the operator-norm
bound imply the quadratic-form comparison
\begin{equation}
 e^{-m}g_{\alpha,t}\preceq\widetilde g_t^\omega
 \preceq e^m g_{\alpha,t}
 \quad\text{along }\gamma.
 \label{eq:h_proof_metric_comparison}
\end{equation}
No commutativity between the response tensor and random operator is needed.
Combining the path bound and metric comparison yields
\begin{align}
 \mathcal E_{\mathcal M}(\gamma)
 +8\alpha\operatorname{Hel}_{t,\mathcal B}^2(\tau,\tau^+)
 &\le\int_0^1 g_{\alpha,t,\gamma(\nu)}(\dot\gamma,\dot\gamma)\,\mathrm d\nu\notag\\
 &\le e^m\int_0^1
 \widetilde g_{t,\gamma(\nu)}^\omega(\dot\gamma,\dot\gamma)\,\mathrm d\nu
 =e^m\Delta\varphi_{t,\omega}.
\end{align}
The energy increment is nonnegative. The base distance is at most the path
length, whose square is at most $\mathcal E_{\mathcal M}(\gamma)$ on a
unit interval. This proves both endpoint bounds.
\end{proof}

\subsection{Approximate response geometry}
\begin{proof}[Proof of Corollary~\ref{cor:learned_response_budget}]
Let $a=g_\rho^{\mathcal M}(\Xi,\Xi)\ge0$ and
$b=\widehat{\mathcal H}_{t,\rho}(\Xi,\Xi)\ge0$.
For $\kappa=\max\{\alpha^{-1},\eta\}$,
\begin{equation}
 \mathcal H_{t,\rho}(\Xi,\Xi)
 \le b+\eta a\le\kappa(a+\alpha b)
 =\kappa\widehat g_{\alpha,t,\rho}(\Xi,\Xi).
 \label{eq:h_proof_error_comparison}
\end{equation}
Apply Eq.~\ref{eq:h_proof_path_bound} to $\widehat\gamma$, compare
$\widehat g_\alpha$ with its random deformation, and use the energy
identity for $\widehat\varphi_t^\omega$. This gives
Eq.~\ref{eq:h_theory_fit_error_bound}.
\end{proof}

The same argument retains a motion term:
\begin{equation}
 (1-\alpha\eta)\mathcal E_{\mathcal M}(\widehat\gamma)
 +8\alpha\operatorname{Hel}_{t,\mathcal B}^2
 (\widehat\gamma(0),\widehat\gamma(1))
 \le e^{\widehat m_{t,\omega}}\Delta\widehat\varphi_{t,\omega}.
 \label{eq:h_proof_approx_budget}
\end{equation}
The motion coefficient is nonnegative when $\alpha\eta\le1$.
The error assumption is a one-sided spectral bound. A small empirical
loss on a finite probe set does not imply it. The proof only needs the
bound on visited points and velocity directions, but relating these to
training probes requires an additional generalization argument.

\subsection{Adaptive and frozen response geometry}
\begin{proof}[Proof of Proposition~\ref{prop:h_dynamic_geometry}]
For $q(z\mid x,y)=\mathcal N(z;x^2,1)$,
$\partial_x\log q=2x(z-x^2)$ and $\partial_y\log q=0$.
Hence
\begin{equation}
 \mathcal H(x,y)=\operatorname{diag}(4x^2,0),\qquad
 G_\alpha(x,y)=\operatorname{diag}(1+4\alpha x^2,1).
 \label{eq:h_proof_example_metric}
\end{equation}
Fix a noising time with $\varepsilon=\varepsilon(t)>0$.
Draw independent $z_x,z_y\sim\mathcal N(0,1)$ and set
\begin{equation}
 S^\omega(x,y)=\operatorname{diag}
 \big(z_x\tanh(1+x),z_y\tanh(1+y)\big).
 \label{eq:h_proof_example_field}
\end{equation}
This is a two-term field of the form
\ref{eq:random_field_expansion_t}. It is smooth and self-adjoint under
$G_\alpha$ for every $\alpha$. Its distortion is bounded by
$\varepsilon\max\{|z_x|,|z_y|\}$ on the whole plane. The deformation
energy is
\begin{equation}
 \varphi^\omega(x,y)=\frac{\varepsilon^2}{2}
 \big[z_x^2\tanh^2(1+x)+z_y^2\tanh^2(1+y)\big].
 \label{eq:h_proof_example_energy}
\end{equation}
The Hilbert--Schmidt norm is the sum of squared diagonal entries in the
metric-orthonormal frame, so no state-dependent energy term is omitted.
Define
\begin{equation}
 f_z(u)=\varepsilon^2z^2\tanh(1+u)
 \operatorname{sech}^2(1+u)e^{-\varepsilon z\tanh(1+u)}.
 \label{eq:h_proof_example_force}
\end{equation}
The update from $(0,0)$ is
\begin{equation}
 \dot x_\alpha=\frac{f_{z_x}(x_\alpha)}{1+4\alpha x_\alpha^2},\qquad
 \dot y=f_{z_y}(y),\qquad x_\alpha(0)=y(0)=0.
 \label{eq:h_proof_example_ode}
\end{equation}
These smooth vector fields are bounded, so the solutions exist on $[0,1]$.
Almost surely $z_x,z_y\ne0$; their velocities are positive on the
nonnegative axes. In particular, $y(1)>0$ and is independent of $\alpha$.

Write $b_\alpha=x_\alpha(1)$. Separation of variables gives
\begin{equation}
 1=\int_0^{b_\alpha}\frac{1+4\alpha u^2}{f_{z_x}(u)}\,\mathrm du.
 \label{eq:h_proof_example_endpoint}
\end{equation}
We have $0<b_\alpha\le b_0$. On $[0,b_0]$, the function $f_{z_x}$ is
positive and bounded above. The integral identity first gives
$b_\alpha=O(\alpha^{-1/3})$. Continuity at zero then implies
\begin{equation}
 b_\alpha\sim\left(\frac{3f_{z_x}(0)}{4\alpha}\right)^{1/3}.
 \label{eq:h_proof_example_scaling}
\end{equation}
For equal-variance Gaussians, the squared Hellinger response is
\begin{equation}
 1-e^{-b_\alpha^4/8}
 \sim\frac18\left(\frac{3f_{z_x}(0)}4\right)^{4/3}\alpha^{-4/3}.
 \label{eq:h_proof_example_hellinger}
\end{equation}
The constants are positive and may depend on the field realization, but
not on $\alpha$. At the initial point, $\mathcal H(0,0)=0$.
Freezing this tensor gives $G_{\mathrm{frozen}}=I$ for all $\alpha$.
Its endpoint is $b_0>0$, so the response remains the positive constant
$1-e^{-b_0^4/8}$. This proves the claim.
\end{proof}

The example uses a single response head and isolates two deformation
directions. It does not establish equal displacement budgets, centered
increments, or universal superiority over a fixed metric.

\subsection{Prediction error and numerical integration}
Let $P_t(\tau)=(p_t^B(\cdot\mid\tau))_{B\in\mathcal B}$ be the actual
conditional laws of interest and
$Q_t(\tau)=(q_{\phi,t}^B(\cdot\mid\tau))_{B\in\mathcal B}$.
For families $P,Q$, write
\[
 \operatorname{Hel}_{\mathcal B}^2(P,Q)
 =\frac1{2|\mathcal B|}\sum_B\int(\sqrt{p^B}-\sqrt{q^B})^2\mathrm d\mu_B.
\]
Suppose $\operatorname{Hel}_{\mathcal B}(P_t(x),Q_t(x))\le\zeta(x)$
at both endpoints. The triangle inequality gives
\begin{equation}
 \operatorname{Hel}_{\mathcal B}(P_t(\tau),P_t(\tau^+))
 \le\zeta(\tau)+\zeta(\tau^+)
 +\sqrt{\frac{\kappa e^m}{8}\Delta\varphi},
 \label{eq:h_proof_prediction_transfer}
\end{equation}
where $m,\Delta\varphi$ are computed for the actual flow and
$\kappa=\alpha^{-1}$ for the ideal metric or
$\max\{\alpha^{-1},\eta\}$ for the learned metric. Reference-chain
likelihood training alone does not guarantee the endpoint error assumption
on the refined chain.

For a piecewise smooth numerical interpolant $\gamma^{\mathrm{num}}$, set
\begin{equation}
 r(\nu)=\dot\gamma^{\mathrm{num}}(\nu)
 -\operatorname{grad}_{\widetilde g}\varphi(\gamma^{\mathrm{num}}(\nu)),
 \qquad \mathcal R=\int_0^1\|r(\nu)\|_{\widetilde g}^2\,\mathrm d\nu.
 \label{eq:h_proof_numerical_residual}
\end{equation}
Let $E=\int_0^1\|\dot\gamma^{\mathrm{num}}\|_{\widetilde g}^2\mathrm d\nu$
and $\Delta\varphi^{\mathrm{num}}$ be the endpoint energy change.
The chain rule and Cauchy--Schwarz imply
\[
 E=\Delta\varphi^{\mathrm{num}}
 +\int_0^1\widetilde g(r,\dot\gamma^{\mathrm{num}})\,\mathrm d\nu
 \le[\Delta\varphi^{\mathrm{num}}]_++\sqrt{\mathcal R E}.
\]
Thus $\sqrt E\le\sqrt{[\Delta\varphi^{\mathrm{num}}]_+}+\sqrt{\mathcal R}$.
Under the same response domination and metric comparison along this path,
\begin{equation}
 \operatorname{Hel}_{t,\mathcal B}^2
 (\gamma^{\mathrm{num}}(0),\gamma^{\mathrm{num}}(1))
 \le\frac{\kappa e^m}{8}
 \left(\sqrt{[\Delta\varphi^{\mathrm{num}}]_+}+\sqrt{\mathcal R}\right)^2,
 \label{eq:h_proof_numerical_bound}
\end{equation}
where $[a]_+=\max\{a,0\}$. A fixed integration step count does not provide
a bound on $\mathcal R$.

\subsection{Random draws and changes in noising time}
The distortion constant depends on the field realization. If the right-hand
side is integrable and response domination holds with deterministic $\kappa$,
conditioning on the current trajectory gives
\begin{equation}
 \mathbb E_\omega[
 \operatorname{Hel}_{t,\mathcal B}^2(\tau,\tau^+)\mid\tau]
 \le\frac\kappa8\,
 \mathbb E_\omega[e^m\Delta\varphi\mid\tau].
 \label{eq:h_proof_expected_bound}
\end{equation}
Gaussian coefficients need not admit a uniform deterministic distortion bound.

The one-step theorem compares predictions at the same noising label. For
the chain evaluated at $s_k$, write
$a_k=\sqrt{\kappa_k e^{m_k}\Delta\varphi_k/8}$ and
\[
 b_k=\operatorname{Hel}_{\mathcal B}
 \big(Q_{s_k}(\tau_{t_{k+1}}),Q_{s_{k+1}}(\tau_{t_{k+1}})\big),
 \quad k=0,\ldots,K-2.
\]
Repeated use of the triangle inequality yields
\begin{equation}
 \operatorname{Hel}_{\mathcal B}
 \big(Q_{s_0}(\tau_{t_0}),Q_{s_{K-1}}(\tau_{t_K})\big)
 \le\sum_{k=0}^{K-1}a_k+\sum_{k=0}^{K-2}b_k.
 \label{eq:h_proof_time_change}
\end{equation}
The $b_k$ terms account for explicit changes of the predictive family with
noising time. None of these response bounds proves convergence to a
prescribed source distribution.

\subsection{Distributional error of residual reverse generation}
\label{app:reverse_distribution_bound}
This statement concerns the Euclidean action representation used by the robot
policy. Fix an observation condition $c$, let $p_k^\psi$ be the forward
marginal at step $k$, and let $q_k^\psi(\mathbf x_{k-1},\mathbf x_k\mid c)$
be the joint law of adjacent states. Define
\begin{equation}
\epsilon_k(c)^2
=\mathbb E_{q_k^\psi(\cdot\mid c)}
\left[\|F_{\theta,k}(\mathbf x_k,c)-\mathbf x_{k-1}\|_2^2\right].
\label{eq:population_reverse_error}
\end{equation}
With uniform step sampling, Eq.~\ref{eq:reverse_residual_objective} becomes
$\mathcal L_{\mathrm{rev}}=(KD)^{-1}\sum_{k=1}^{K}
\mathbb E_c[\epsilon_k(c)^2]$.
The population minimizer is
$d_k^*(x,c)=\mathbb E[\mathbf x_{k-1}-\mathbf x_k\mid\mathbf x_k=x,c]$.
If multiple predecessors remain possible, the conditional variance produces
irreducible reconstruction error. It is included in $\epsilon_k(c)$.

\begin{proposition}[Conditional distributional error]
Assume finite second moments for the source and forward marginals, finite
$\epsilon_k(c)$, and that each $F_{\theta,k}(\cdot,c)$ is globally
$L$-Lipschitz. The distribution $p_{\mathrm{gen}}(\cdot\mid c)$ obtained
from Eq.~\ref{eq:reverse_residual_sampling} satisfies
\begin{equation}
\begin{aligned}
W_2(p_{\mathrm{gen}}(\cdot\mid c),p_{\mathrm{data}}(\cdot\mid c))
&\le L^K W_2(r_\eta(\cdot\mid c),p_T^\psi(\cdot\mid c))\\
&\quad+\sum_{k=1}^{K}L^{k-1}\epsilon_k(c).
\end{aligned}
\label{eq:reverse_distribution_bound}
\end{equation}
\end{proposition}
\begin{proof}
Write $\widehat p_K=r_\eta$ and
$\widehat p_{k-1}=(F_{\theta,k})_\#\widehat p_k$, suppressing $c$.
Here $F_\#p$ denotes the distribution of $F(X)$ for $X\sim p$.
The adjacent-state joint law couples
$(F_{\theta,k})_\#p_k^\psi$ and $p_{k-1}^\psi$, hence
\[
W_2((F_{\theta,k})_\#p_k^\psi,p_{k-1}^\psi)\le\epsilon_k(c).
\]
The triangle inequality and Lipschitz stability of pushforwards give
\[
W_2(\widehat p_{k-1},p_{k-1}^\psi)
\le L\,W_2(\widehat p_k,p_k^\psi)+\epsilon_k(c).
\]
Iterating from $k=K$ to $1$ proves the claim, since
$p_0^\psi=p_{\mathrm{data}}$.
\end{proof}
The bound requires accurate source fitting, small population reconstruction
errors, and controlled error amplification. Low empirical training loss alone
does not establish these conditions. It is an error bound for the implemented
discrete maps, not a flow-matching consistency theorem or a guarantee for
an arbitrary finite trained model.

\clearpage

\begin{algorithm}[t]
\caption{Two-Axis Geometry-First Forward Process}
\label{alg:two_axis_geometry_first}
\small
\begin{algorithmic}[1]
\Require Expert data
$\mathcal D=\{(\tau_0^{(i)},c^{(i)})\}_{i=1}^{N}$;
base metric $g^{\mathcal M}$;
blocks $\mathcal B$;
number of probes $J$ and scale $\delta$;
refinement weight $\alpha$;
time grid $0=t_0<\cdots<t_K=1$;
random-field construction and amplitude $\varepsilon(t)$.
\Ensure Refined metric field
$g^{\mathcal M}_{\psi,t,\rho}$
and forward training data $\mathcal D_{\mathrm{fwd}}$.

\Statex \textbf{Learn horizon-response geometry ($h$ axis)}
\State Generate reference chains with the base random metric
kernel, using $s_k=t_{k+1}$.
\State Store reference tuples
$(c,\tau_0,t,\tau_t)$ in $\mathcal D_{\mathrm{ref}}$.
\State Fit $q_{\phi,t}^{B}$ using
$\mathcal L_{\mathrm{resp}}$
(Eq.~\ref{eq:response_predictor_training});
freeze $\phi$.
\State $\mathcal D_{\mathrm{met}}\gets\emptyset$.
\ForAll{$(c,\tau_0,t,\tau_t)\in\mathcal D_{\mathrm{ref}}$}
    \State Construct structured probes
    $\{\Xi_{\tau_t}^{(j)}\}_{j=1}^{J}$
    using Eq.~\ref{eq:structured_h_perturbation},
    normalized under $g^{\mathcal M}_{\tau_t}$.
    \For{$j=1,\ldots,J$}
        \State $\tau^{\pm,j}\gets
        \operatorname{Exp}^{\mathcal M}_{\tau_t}
        (\pm\delta\Xi_{\tau_t}^{(j)})$.
        \State Compute $r_j^\delta(t,\tau_t)$
        using Eq.~\ref{eq:directional_deviation}.
        \State Add
        $(t,\tau_t,\Xi_{\tau_t}^{(j)},r_j^\delta(t,\tau_t))$
        to $\mathcal D_{\mathrm{met}}$.
    \EndFor
\EndFor
\State Fit $R_\psi=L_\psi L_\psi^\star$
on $\mathcal D_{\mathrm{met}}$ using
$\mathcal L_{\mathrm{met}}$
(Eq.~\ref{eq:metric_refinement_fit_v2});
freeze $\psi$.
\State Define
$\bar g_{t,\rho}\gets g^{\mathcal M}_{\psi,t,\rho}$
using Eq.~\ref{eq:refined_metric_v2}.

\Statex \textbf{Generate random metric corruption ($t$ axis)}
\State If source calibration is used, calibrate with pilot chains
under the refined metric.
\State Freeze the forward configuration.
\State $\mathcal D_{\mathrm{fwd}}\gets\emptyset$.
\ForAll{$(\tau_0,c)\in\mathcal D$}
    \State $\tau_{t_0}\gets\tau_0$.
    \For{$k=0,\ldots,K-1$}
        \State $s_k\gets t_{k+1}$.
        \State Draw a fresh $\omega_k$ and construct a smooth field
        $S_{s_k}^{\omega_k}$ that is self-adjoint
        under $\bar g_{s_k}$.
        \State Define the deformed metric field
        \[
        \widetilde g_{s_k}^{\omega_k}
        \gets
        \Phi_{\varepsilon(s_k)}
        (\bar g_{s_k},S_{s_k}^{\omega_k}).
        \]
        \State Define the deformation energy
        \[
        \varphi_{s_k}^{\omega_k}(\rho)
        \gets
        \frac{\varepsilon(s_k)^2}{2}
        \bigl\|S_{s_k}^{\omega_k}(\rho)\bigr\|
        _{\mathrm{HS},\bar g_{s_k,\rho}}^2.
        \]
        \State Integrate, with $s_k$ and $\omega_k$ fixed,
        \[
        \dot\gamma_k(\nu)
        =
        \operatorname{grad}_{\widetilde g_{s_k}^{\omega_k}}
        \varphi_{s_k}^{\omega_k}(\gamma_k(\nu)),
        \qquad
        \gamma_k(0)=\tau_{t_k},
        \quad \nu\in[0,1].
        \]
        \State $\tau_{t_{k+1}}\gets\gamma_k(1)$.
    \EndFor
    \State Add
    $(c,\tau_{t_0:t_K},\gamma_{0:K-1})$
    to $\mathcal D_{\mathrm{fwd}}$.
\EndFor
\State \Return
$g^{\mathcal M}_{\psi,\cdot,\cdot},
\mathcal D_{\mathrm{fwd}}$.
\end{algorithmic}
\end{algorithm}

Freezing $\psi$ fixes the learned parameters, not the metric values.
Within each transition, the metric and operator field are evaluated
at the evolving state $\gamma_k(\nu)$, and the energy differential
includes all state dependence. Store adjacent forward states for the residual
objective in Eq.~\ref{eq:reverse_residual_objective}.
For the robot implementation, train the reverse policy on these fixed pairs,
freeze its observation encoder, and fit $r_\eta(\cdot\mid c)$ to terminal
chunks from independent realizations of the same frozen forward process.
Source fitting changes neither the forward process nor the reverse policy.
Appendix~\ref{app:real_details} gives the conditional likelihood and sampling
procedure.

\clearpage
\section{Additional Experimental Details}
\label{app:experiments}

\subsection{Forward Corruption Across Geometries (Q1)}
\label{app:q1_details}

\paragraph{Trajectory families.}
Each space contains three smooth trajectories with a shared initial segment
and different later motions. Each trajectory contains $H+1=80$ actions.
The planar trajectories branch in $\mathbb{R}^2$; the spherical trajectories
share an arc before separating in longitude; the rotation trajectories share
an initial rotation before diverging into three orientation modes.
Distances are intrinsic to the corresponding space. On $SO(3)$, increments
use the left-trivialized representation of the method.
For each method, space, and corruption level, we use 40 random draws per
mode, giving 120 corrupted trajectories.

\paragraph{Random metric field.}
The field is instantiated through an intrinsic radial-basis expansion,
\begin{equation}
S^\omega(x)
=\sum_{m=1}^{M}\sum_{j=1}^{J}
a_{mj}^\omega k_\ell\!\left(d(x,c_j)\right)B_m,
\qquad
a_{mj}^\omega\sim\mathcal N(0,\sigma_S^2),
\label{eq:exp_random_field}
\end{equation}
where $d$ is the intrinsic distance, $\{B_m\}$ is a Frobenius-orthonormal
basis of symmetric operators in the tangent representation, and
$k_\ell(r)=\exp(-r^2/(2\ell^2))$.
We use $J=12$, $\sigma_S=0.18$, and eight integration steps for the
metric-induced flow. The length scales are $1.2$, $1.5$, and $2.2$ for
$\mathbb{R}^2$, $S^2$, and $SO(3)$, respectively, and are fixed across
corruption levels. Trajectory updates are induced by the deformation energy and metric-gradient flow of Sec.~\ref{sec:random_metric_kernel}.

\paragraph{Baselines.}
Coordinate Gaussian adds independent noise in the chosen coordinate
representation and projects the result onto $S^2$ or $SO(3)$ when needed.
Correlated Gaussian samples a squared-exponential Gaussian process over the
action horizon and maps tangent perturbations through the exponential map;
the horizon is normalized to $[0,1]$ and the correlation length is $0.13$.
Exp-map Gaussian uses independent isotropic tangent increments.
Fixed-metric Brownian takes ten Brownian steps under the canonical metric,
following standard manifold diffusion
constructions~\citep{debortoli2022riemannian,huang2022riemannian}.

\paragraph{Matched corruption strength.}
After a method proposes a noisy trajectory, we radially rescale its intrinsic
tangent displacements from the clean trajectory to satisfy
\begin{equation}
\left(\frac{1}{H+1}\sum_{h=0}^{H}
d^2(A_{0,h},A_{t,h})\right)^{1/2}=r_t,
\qquad r_t=0.30t,
\label{eq:matched_rms}
\end{equation}
for $t\in\{0.2,0.4,0.6,0.8,1.0\}$.
This rescaling is used only for controlled evaluation and is not part of the
proposed transition kernel. RMS displacement is recorded to verify matching.

\paragraph{Geometry metrics.}
We measure distortion of distances between nearby actions:
\begin{equation}
D_{\mathrm{local}}=
\frac{\displaystyle\sum_{j=1}^{J_{\mathrm{loc}}}\sum_{h=0}^{H-j}
\left|d(A_{t,h},A_{t,h+j})-d(A_{0,h},A_{0,h+j})\right|}
{\displaystyle\sum_{j=1}^{J_{\mathrm{loc}}}\sum_{h=0}^{H-j}
d(A_{0,h},A_{0,h+j})},
\qquad J_{\mathrm{loc}}=3.
\label{eq:local_geometry_distortion}
\end{equation}
Trajectory roughness measures second-order variation of intrinsic increments,
using parallel transport on $S^2$ and left-trivialized increments on $SO(3)$.
Path-length distortion is
\begin{equation}
D_L=\frac{|L(\tau_t)-L(\tau_0)|}{L(\tau_0)},
\qquad L(\tau)=\sum_{h=0}^{H-1}d(A_h,A_{h+1}).
\label{eq:path_length_distortion}
\end{equation}
Lower values are better for all three metrics.

The two distortion metrics need not have different numerical values.
For example, if all included distances within a trajectory are scaled by
a common factor $a>0$, then both normalized definitions give $|a-1|$.
This illustrates compatibility of equal values with different definitions;
it does not assert uniform scaling for the measured trajectories.
For Random Metric on $SO(3)$ in
Tables~\ref{tab:cross_space_corruption} and~\ref{tab:cross_space_corruption_full},
the reported means and standard deviations coincide at the shown precision
($0.459\pm0.116$), and both entries are retained.

\paragraph{Complete results.}
Table~\ref{tab:cross_space_corruption_full} contains all five methods at
$t=1$. Figure~\ref{fig:qualitative_corruption} in the main text shows
the qualitative comparison across all three spaces. Q1 evaluates the base kernel without response-based metric
refinement.

\begin{table*}[t]
\centering
\small
\caption{Complete matched-strength comparison at $t=1$. Intrinsic RMS displacement is $0.30$ for every trajectory. Values are mean$\pm$std over 120 corrupted trajectories; lower is better.}
\label{tab:cross_space_corruption_full}
\resizebox{\linewidth}{!}{%
\begin{tabular}{llccc}
\toprule
Space & Method & Local geom. $\downarrow$ & Roughness $\downarrow$ & Path-length dist. $\downarrow$ \\
\midrule
\multirow{5}{*}{$\mathbb{R}^2$} & Coordinate Gaussian & $3.784\pm0.270$ & $2.9625\pm0.1073$ & $8.321\pm0.612$ \\
 & Correlated Gaussian & $0.414\pm0.097$ & $0.0116\pm0.0051$ & $0.175\pm0.105$ \\
 & Exp-map Gaussian & $3.784\pm0.242$ & $2.9507\pm0.1226$ & $8.284\pm0.594$ \\
 & Fixed-metric Brownian & $3.762\pm0.257$ & $2.9442\pm0.1232$ & $8.207\pm0.604$ \\
 & \cellcolor{gray!20} Random Metric (Ours) & \cellcolor{gray!20} $\mathbf{0.329\pm0.099}$ 
 & \cellcolor{gray!20} $\mathbf{0.0015\pm0.0010}$ & \cellcolor{gray!20} $\mathbf{0.120\pm0.077}$ \\
\midrule
\multirow{5}{*}{$S^2$} & Coordinate Gaussian & $7.265\pm0.907$ & $2.9621\pm0.1215$ & $15.393\pm1.943$ \\
 & Correlated Gaussian & $0.795\pm0.324$ & $0.1955\pm0.5566$ & $0.616\pm0.385$ \\
 & Exp-map Gaussian & $7.386\pm0.958$ & $2.9762\pm0.1258$ & $15.700\pm2.073$ \\
 & Fixed-metric Brownian & $7.406\pm0.940$ & $2.9586\pm0.1180$ & $15.629\pm1.884$ \\
 & \cellcolor{gray!20} Random Metric (Ours) & \cellcolor{gray!20} $\mathbf{0.351\pm0.107}$ 
 & \cellcolor{gray!20} $\mathbf{0.0013\pm0.0010}$ & \cellcolor{gray!20} $\mathbf{0.308\pm0.144}$ \\
\midrule
\multirow{5}{*}{$SO(3)$} & Coordinate Gaussian & $9.359\pm1.285$ & $2.9840\pm0.0834$ & $19.559\pm2.556$ \\
 & Correlated Gaussian & $1.051\pm0.477$ & $0.4087\pm0.8123$ & $0.993\pm0.538$ \\
 & Exp-map Gaussian & $9.617\pm1.326$ & $2.9789\pm0.1046$ & $20.071\pm2.682$ \\
 & Fixed-metric Brownian & $9.651\pm1.369$ & $2.9807\pm0.0880$ & $20.152\pm2.657$ \\
 & \cellcolor{gray!20} Random Metric (Ours) & \cellcolor{gray!20} $\mathbf{0.459\pm0.116}$ 
 & \cellcolor{gray!20} $\mathbf{0.0015\pm0.0013}$ & \cellcolor{gray!20} $\mathbf{0.459\pm0.116}$ \\
\bottomrule
\end{tabular}}
\end{table*}




\subsection{Learned Reverse Recovery and Generation (Q2)}
\label{app:q2_details}

\paragraph{Data and forward chains.}
We construct continuous three-mode expert distributions on $\mathbb{R}^2$
and $SO(3)$, with $H+1=24$ actions per trajectory.
The training set contains 500 expert trajectories and one independent
forward chain per trajectory. Each chain has five steps, with matched
one-step intrinsic RMS displacement increasing linearly from $0.055$ to
$0.090$. The compared kernels are IID Gaussian, correlated Gaussian, and
Random Metric. On $SO(3)$, Gaussian increments are mapped from the Lie
algebra with the exponential map.

\paragraph{Reverse model and evaluation.}
All kernels use the same time-conditioned residual denoiser, optimizer,
architecture, and training budget. Given $\tau_k$, the model predicts the
chart-space residual to $\tau_{k-1}$.
Recovery begins at a held-out terminal corruption with a known clean
trajectory. Generation fits an intrinsic-rank PCA representation followed
by a three-component full-covariance Gaussian mixture to the terminal law,
then applies the learned reverse chain to samples from that source.
The prior family is shared across methods; its fitted parameters may differ.
PCA rank is selected from the supported terminal variance to exclude
numerical-null directions.

Recovery is evaluated using intrinsic RMS error and local-geometry
distortion. Generation uses sliced Wasserstein distance (SWD), RBF
MMD~\citep{gretton2012mmd}, and local-geometry distortion relative to the
nearest expert trajectory. SWD and MMD are evaluated in a data-supported
PCA subspace, excluding numerical-null directions instead of amplifying
them through whitening. For $SO(3)$, distributional metrics use a common
logarithmic chart; trajectory geometry metrics remain intrinsic.
The fitted terminal source provides a synthetic generation test rather
than a universal source-matching construction.

Table~\ref{tab:q2_reverse_generation} reports the mean and standard deviation
of each run-level metric across three random-seed runs. This variation across
runs is distinct from the variation across 120 corrupted trajectories in Q1.
The three-component PCA--Gaussian-mixture source here is unconditional and
specific to the synthetic diagnostic. The robot conditional source in
Appendix~\ref{app:real_details} instead uses five components and observation
conditioning.



\subsection{Two-Axis Ablation}
\label{sec:two_axis_ablation}
We further analyze the complementary roles of the response-based $h$-axis refinement and the stochastic $t$-axis metric corruption.
We ablate response-based metric refinement along $h$ and random metric
corruption along $t$ on $\mathbb{R}^2$. The $h$-only variant uses tangent
Gaussian noise under the learned response metric; $t$ only uses the base
random metric kernel. Full uses the learned response metric inside that
kernel. The metric is trained from frozen cross-segment predictions and
structured KL probes, as in Sec.~\ref{sec:horizon_refinement}.
We use an independent split and training budget, so its absolute values are
compared within this ablation.

Table~\ref{tab:q3_ablation} shows distinct effects. The $h$-only variant best
preserves predictive responses, while $t$ only has the lowest forward
geometry distortion, SWD, and generated geometry distortion.
Combining the axes reduces recovery RMS from $0.150$ for $t$ only to $0.067$,
the lowest among all variants, and reduces response change from $0.406$ to
$0.245$. The full model therefore improves recoverability while retaining
lower forward geometry distortion than coordinate corruption.

\begin{table}[h]
\centering
\small
\caption{Response-based $2\times2$ ablation on $\mathbb{R}^2$ Response change is defined in Eq.~\ref{eq:q3_response_change}; lower is better for every column.}
\label{tab:q3_ablation}
\resizebox{\linewidth}{!}{%
\begin{tabular}{lccccc}
\toprule
Variant & Resp. change & Fwd. geom. & Recovery RMS & SWD & Gen. geom. \\
\midrule
Neither & $0.108$ & $0.461$ & $0.119$ & $3.194$ & $0.142$ \\
$h$ only & $\mathbf{0.078}$ & $0.458$ & $0.112$ & $2.241$ & $0.132$ \\
$t$ only & $0.406$ & $\mathbf{0.074}$ & $0.150$ & $\mathbf{1.245}$ & $\mathbf{0.064}$ \\
\cellcolor{gray!20} $h+t$ (Full) & \cellcolor{gray!20} $0.245$ & \cellcolor{gray!20} $0.205$ 
& \cellcolor{gray!20} $\mathbf{0.067}$ & \cellcolor{gray!20} $2.050$ & \cellcolor{gray!20} $0.102$ \\
\bottomrule
\end{tabular}}
\end{table}

\paragraph{Metric learning.}
We generate a reference corruption set with the base random metric kernel
and train the cross-segment conditional predictor $q^B_{\phi,t}$.
After freezing $\phi$, we evaluate symmetric structured probes
$\tau^{\pm,j}=\operatorname{Exp}_{\tau}(\pm\delta\Xi^{(j)})$
using the KL responses to symmetric perturbations in Sec.~\ref{sec:horizon_refinement}.
These responses supervise the rank-$4$ positive-semidefinite operator
$R_\psi=L_\psi L_\psi^\star$ in the refined trajectory metric
$g^{\mathcal M}_{\psi,t,\tau}$.
We use four contiguous held-out blocks, eight smooth low-frequency horizon
probes, $\delta=0.06$, and $\alpha=8$.

\paragraph{Variants and training.}
Neither uses coordinate Gaussian noise. The $h$-only variant samples
tangent Gaussian perturbations under the learned response metric without
randomizing that metric. The $t$-only variant uses the random metric kernel
with the base trajectory metric. Full uses the learned response metric as
the base geometry of the random metric kernel.
All variants use the same five-step RMS schedule, reverse architecture,
and optimization budget. The independent Q3 split contains 280 training,
60 validation, and 120 test trajectories; the denoiser is trained for 60 epochs.

\paragraph{Predictive response change.}
We compare clean and terminal trajectories using the same frozen predictor
at noise label $1$:
\begin{equation}
D_{\mathrm{resp}}=
\frac{1}{|\mathcal B|}\sum_{B\in\mathcal B}
\operatorname{Hel}^2\!\left(
q^B_{\phi,1}(\cdot\mid\tau_0),
q^B_{\phi,1}(\cdot\mid\tau_T)
\right).
\label{eq:q3_response_change}
\end{equation}
Conditioning on a trajectory here denotes conditioning on its unmasked
segments, as in Sec.~\ref{sec:horizon_refinement}.
Lower values indicate smaller changes in the predictive relations encoded
by the response model.


\subsection{Robot Evaluation Details (Q3--Q4)}
\label{app:robot_details}

\paragraph{Benchmarks and task metrics.}
Push-T is a planar pushing task with a low-dimensional Euclidean action space.
We report its average and maximum continuous rollout scores. RoboMimic contains
the robot-arm tasks Lift, Can, and Square, while Adroit contains the dexterous
manipulation tasks Door, Pen, Hammer, and Relocate. Task success rate is the
primary metric for both RoboMimic and Adroit.

\begin{figure}[h]
    \centering
    \begin{subfigure}{\columnwidth}
        \centering
        \includegraphics[width=0.8\linewidth]{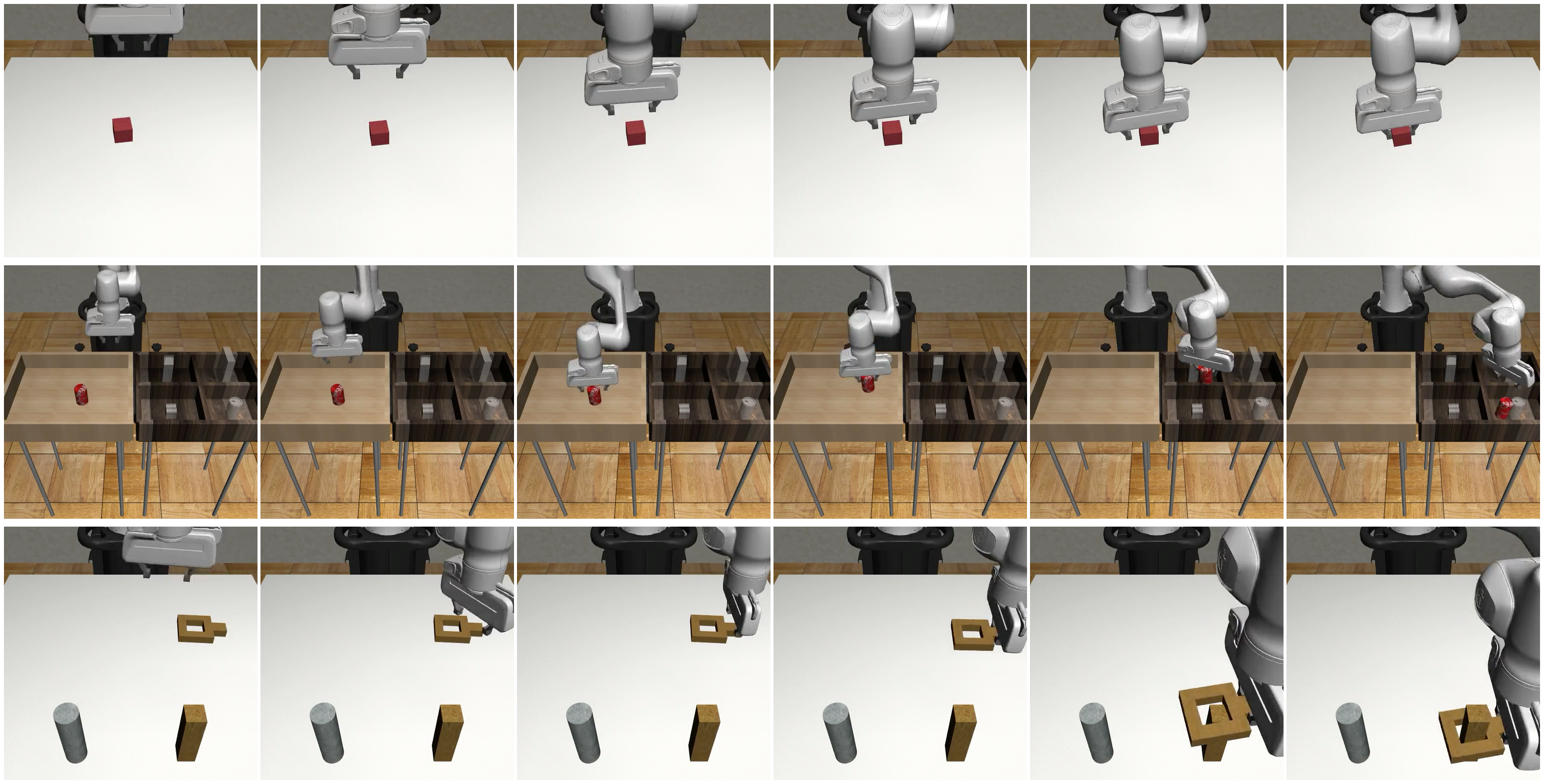}
        \caption{
        Execution snapshots on the RoboMimic benchmark.
        From top to bottom: Lift, Can, and Square.
        }
        \label{fig:robomimic}
    \end{subfigure}

    \begin{subfigure}{\columnwidth}
        \centering
        \includegraphics[width=0.8\linewidth]{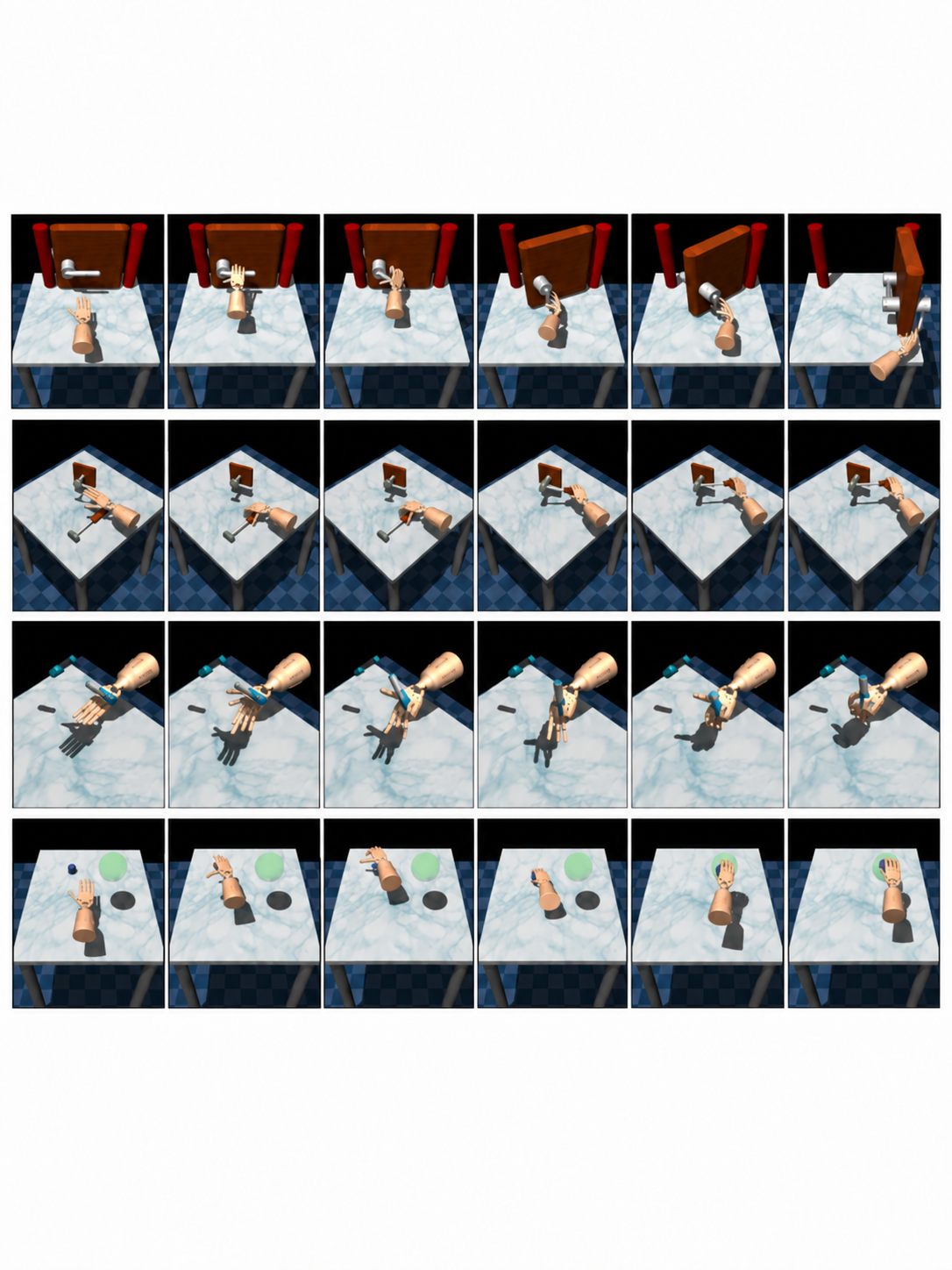}
        \caption{
        Execution snapshots on the Adroit hand benchmark.
        From top to bottom: Door, Hammer, Pen, and Relocate.
        }
        \label{fig:adroit}
    \end{subfigure}
    \caption{ RoboMimic and Adroit tasks.
    }
    \label{fig:robomimic_adroit}
\end{figure}

\paragraph{Robomimic and Adroit Tasks.}
Figures~\ref{fig:robomimic} and~\ref{fig:adroit} show representative
execution snapshots on these two benchmark suites, respectively.
Each row shows the temporal progression of one manipulation episode.

\clearpage

\paragraph{Comparison protocol and source initialization.}
The corruption-based variants are evaluated within each task using common
demonstrations, observation histories, reverse-policy backbones, action
horizons, reverse-training optimizers and update budgets, and evaluation
conditions. These controls do not imply identical complete models or identical
source initialization. Diffusion Policy uses its standard-Gaussian source;
GFC includes a conditional source fitted to its frozen forward terminal law.
Each pipeline is sampled using its corresponding generation procedure.

These are comparisons of complete generative policies under common task
criteria. The learned source is part of GFC, and the results do not isolate
the effect of corruption from source-modeling capacity. In contrast, the
synthetic Q2 comparison uses the same PCA--Gaussian-mixture source family for
every kernel, fitted separately to its terminal samples
(Appendix~\ref{app:q2_details}). Even there, a common fitting protocol does
not imply identical terminal laws or fitting difficulty.

IID Gaussian uses independent coordinate noise; correlated Gaussian/GP noise
introduces temporal correlation; smooth-field coordinate noise directly
perturbs action coordinates. Random Metric ($t$ only) uses the base trajectory
metric, whereas Full ($h+t$) uses its response refinement. Removing the
$h$-axis refinement is different from deleting the exponential factor in
Eq.~\ref{eq:gradient_relation}: the $t$-only kernel retains that factor.
For Euclidean Push-T actions, $\operatorname{Exp}_x(v)=x+v$, so the
exponential-map Gaussian baseline coincides with coordinate Gaussian noise.

\paragraph{Seeds and score aggregation.}
The Push-T results in Tables~\ref{tab:pusht_corruption_controlled}
and~\ref{tab:pusht_external} use three random-seed runs. For each run, the
average and maximum rollout scores are computed first; the tables then report
the mean and standard deviation of these three run-level values. Thus
``Max. score'' is not the maximum selected across seeds. The independently
implemented policy baselines use their own training and sampling formulations;
the common reverse-backbone controls above refer to the corruption-based
comparison, not every external policy implementation.

\paragraph{Action jerk and chunk inconsistency.}
Let $\{a_k\}_{k=1}^{N}$ be the executed action sequence. We measure discrete
action jerk by
\begin{equation}
    J_{\mathrm{jerk}}
    =
    \frac{1}{N-3}
    \sum_{k=1}^{N-3}
    \left\|
        a_{k+3}-3a_{k+2}+3a_{k+1}-a_k
    \right\|_2^2 .
    \label{eq:pusht_jerk}
\end{equation}
This metric penalizes rapid changes in the local action profile.

At replanning step $r$, let $A_h^{(r)}$ denote the action predicted for horizon
position $h$. If the policy executes $s$ actions before replanning, predictions
for the same physical time are compared using
\begin{equation}
    C_{\mathrm{chunk}}
    =
    \frac{1}{|\mathcal I|}
    \sum_{(r,h)\in\mathcal I}
    \left\|
        A_{h+s}^{(r)}-A_h^{(r+1)}
    \right\|_2^2 ,
    \label{eq:pusht_chunk_consistency}
\end{equation}
where $\mathcal I$ contains all valid overlapping indices. We use $s=1$ for
unit-stride replanning. Lower jerk indicates smoother execution, while lower
chunk inconsistency indicates greater agreement between consecutive action
chunks. Each quantity is normalized by the IID Gaussian result for the same
task before aggregation across tasks.

\paragraph{Rotational components.}
When an action contains an orientation, we compute angular increments using the
vector-valued logarithmic map
\begin{equation}
    \omega_h
    =
    \operatorname{Log}\!\left(R_h^\top R_{h+1}\right),
    \label{eq:rot_increment}
\end{equation}
and measure their variation by
\begin{equation}
    J_{\mathrm{rot}}
    =
    \frac{1}{H-2}
    \sum_{h=2}^{H-1}
    \left\|
        \omega_h-\omega_{h-1}
    \right\|_2^2 .
    \label{eq:rot_trajectory_variation}
\end{equation}
This left-trivialized representation avoids treating orientation coordinates
as ordinary Euclidean vectors.

\paragraph{Trajectory quality.}
Table~\ref{tab:robomimic_adroit_geometry} reports jerk and chunk inconsistency
averaged within RoboMimic and Adroit.

\begin{table}[t]
\centering
\small
\caption{Trajectory quality averaged within each benchmark. Values are
normalized by the corresponding IID Gaussian baseline and reported as
mean$\pm$standard deviation. Lower is better.}
\label{tab:robomimic_adroit_geometry}
\resizebox{\linewidth}{!}{%
\begin{tabular}{lcccc}
\toprule
& \multicolumn{2}{c}{RoboMimic}
& \multicolumn{2}{c}{Adroit} \\
\cmidrule(lr){2-3}\cmidrule(lr){4-5}
Forward corruption
& Jerk $\downarrow$
& Chunk inc. $\downarrow$
& Jerk $\downarrow$
& Chunk inc. $\downarrow$ \\
\midrule
IID Gaussian
& $1.000\pm0.041$
& $1.000\pm0.037$
& $1.000\pm0.048$
& $1.000\pm0.043$ \\
Correlated Gaussian / GP
& $0.811\pm0.034$
& $0.842\pm0.031$
& $0.836\pm0.038$
& $0.858\pm0.035$ \\
Smooth-field coordinate noise
& $0.624\pm0.026$
& $0.719\pm0.027$
& $0.658\pm0.031$
& $0.744\pm0.030$ \\
Random Metric ($t$ only)
& $0.671\pm0.028$
& $0.641\pm0.024$
& $0.704\pm0.033$
& $0.666\pm0.027$ \\
\cellcolor{gray!20} Full ($h+t$)
& \cellcolor{gray!20} $\mathbf{0.482\pm0.021}$
& \cellcolor{gray!20} $\mathbf{0.493\pm0.020}$
& \cellcolor{gray!20} $\mathbf{0.521\pm0.025}$
& \cellcolor{gray!20} $\mathbf{0.536\pm0.023}$ \\
\bottomrule
\end{tabular}}
\end{table}

\subsection{Maze2D Protocol and Metrics (Q5)}
\label{app:maze_details}

Maze2D evaluates whether the forward corruption mechanism remains effective
when trajectory structure must be maintained over longer horizons. We consider
U-Maze, Medium, and Large, which provide increasing layout complexity. Within
each environment, all variants use the same trajectory dataset, policy
architecture, prediction horizon, training budget, and evaluation initial
states.

We report goal success together with three trajectory diagnostics. The
invalid-trajectory rate measures the fraction of generated trajectories that
intersect the designated invalid set:
\begin{equation}
    R_{\mathrm{invalid}}
    =
    \frac{1}{N}
    \sum_{i=1}^{N}
    \mathbf{1}\!\left[
        \tau^{(i)}
        \cap
        \mathcal X_{\mathrm{invalid}}
        \neq
        \emptyset
    \right].
    \label{eq:maze_invalid_rate}
\end{equation}
For successful trajectories, path inefficiency is defined as
\begin{equation}
    R_{\mathrm{path}}
    =
    \frac{L(\tau)}{L(\tau^\star)},
    \label{eq:maze_path_ratio}
\end{equation}
where $\tau^\star$ is a shortest valid path for the same start--goal pair. A
value closer to $1$ indicates a more efficient route. Local oscillation is
measured by the action jerk in Eq.~(\ref{eq:pusht_jerk}).

\begin{figure}[t]
    \centering
    \includegraphics[width=0.96\columnwidth]{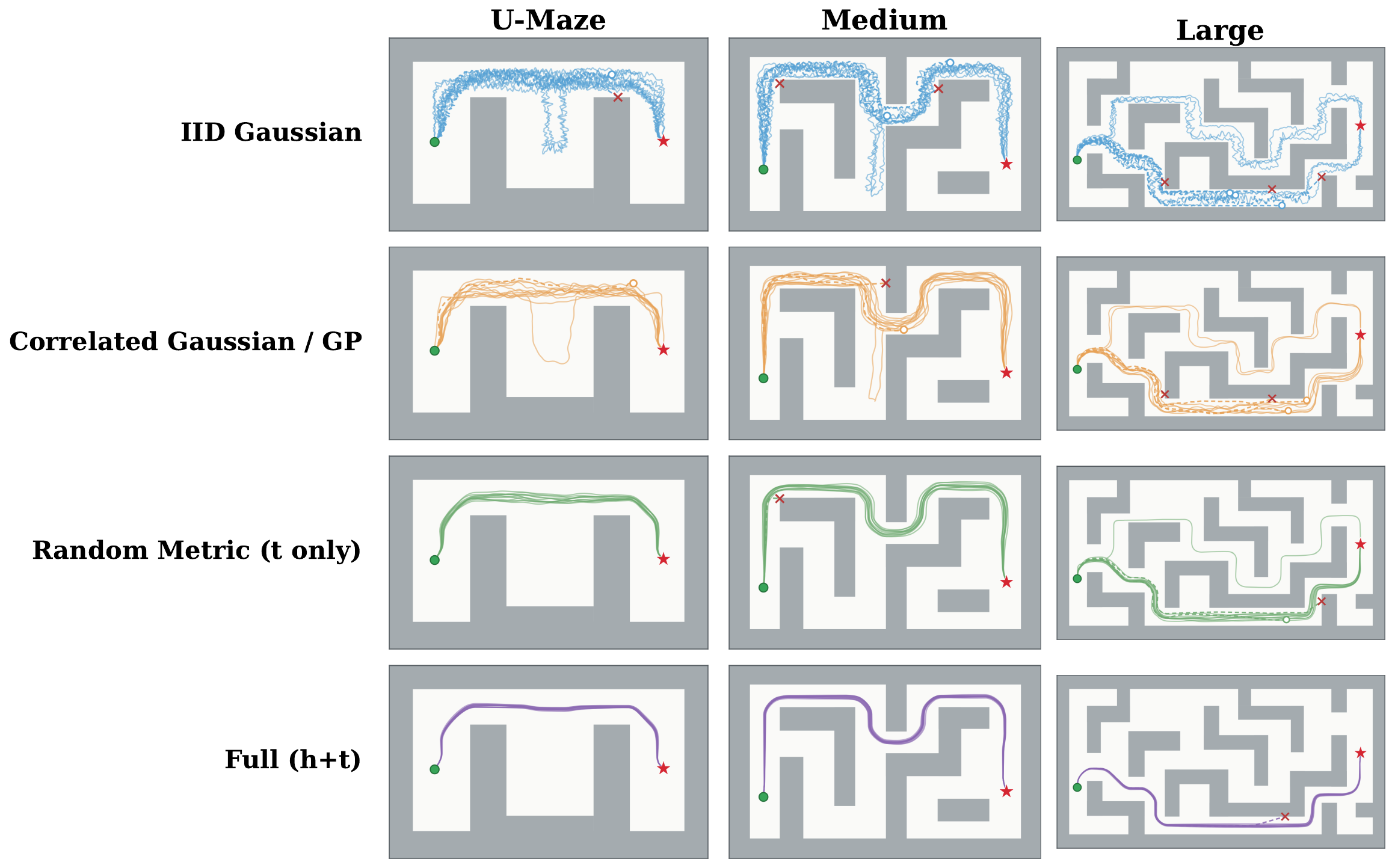}
    \caption{Representative Maze2D trajectories for matched start--goal pairs.
    The examples show route geometry, local oscillation, and crossings into
    invalid regions.}
    \label{fig:maze_trajectories}
\end{figure}

In Table~\ref{tab:maze_results}, path ratio and invalid rate are averaged over
the benchmark, while jerk is normalized by the corresponding IID Gaussian
baseline. Figure~\ref{fig:maze_trajectories} provides qualitative results for
matched start--goal pairs.

\newcommand{\checksetting}[1]{\textit{[#1; to be verified]}}

\subsection{Real-Robot Experimental Details}
\label{app:real_details}

\paragraph{Hardware and tasks.}
\begin{figure}[t]
    \centering
    \includegraphics[width=0.96\columnwidth]{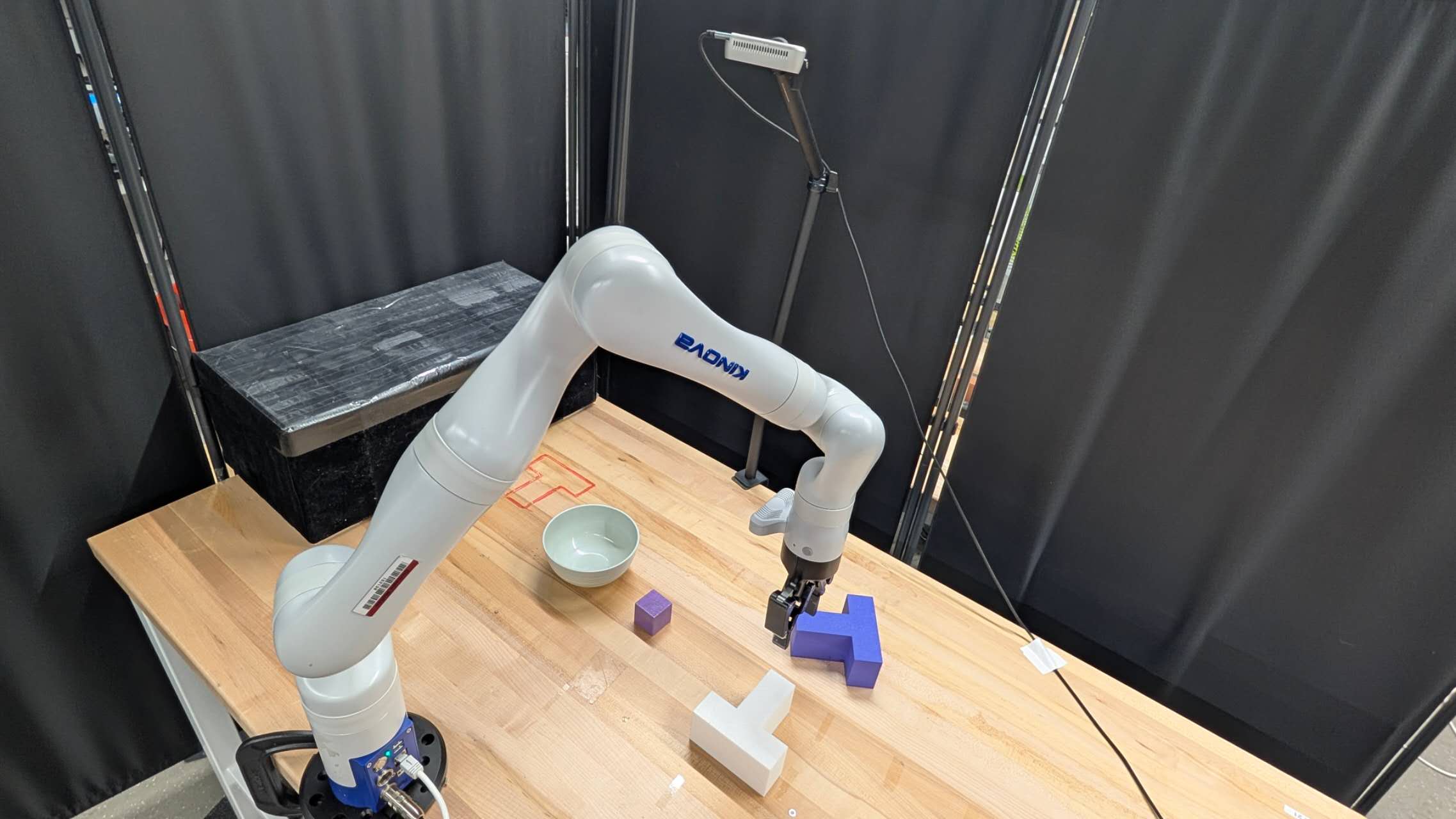}
    \caption{Experimental platform.}
    \label{fig:platform}
\end{figure}
The experimental platform consists of a Kinova Gen3 arm and an Intel RealSense D435 camera (Fig. \ref{fig:platform}).
In \textit{T-block pushing}, the target is indicated by a T-shaped outline on the table. In \textit{Box uprighting}, the robot turns a cardboard box from a flat configuration to an upright configuration.

\paragraph{Demonstrations and observations.}
We collected 200 demonstrations for \textit{T-block pushing} task and  100 demonstrations for \textit{Box uprighting} task, using kinesthetic teaching.
Demonstrations record synchronized camera observations,
robot states, and actions.

The policies use RGB images and robot proprioception with a two-step
observation history. The camera records $848\times480$ images at 30\,Hz;
images are cropped to $320\times240$ for policy training.

\paragraph{Action chunks and execution.}
The policy predicts an action chunk containing 16 actions.
At each replanning step, 8 actions are executed before a new chunk is generated.
\rev{Actions are executed at 50\,Hz; a new chunk is generated after eight actions.}
Actions are represented as Cartesian end-effector increments and normalized using the training-set preprocessing.

\paragraph{Evaluation criteria.}
T-block pushing requires completing the pushing sequence and aligning the
block with the marked target outline. Moving close to the target without
meeting this alignment criterion is unsuccessful. The evaluation comprises
20 unobstructed trials, 40 with a bowl, and 40 with both a bowl and an
additional object, with varying initial poses. Box uprighting requires a
stable upright configuration after out-of-plane rotation; partial rotation
followed by slipping or falling back is unsuccessful. Each policy is evaluated
in 100 trials per task.

The real-robot protocol differs from the original DP real-world Push-T
experiment in robot setup, demonstration distribution, observations, and
configuration distribution. Both tasks require final alignment, so alignment
alone does not explain differences between the published percentages.
The state-input simulated Push-T values in Table~\ref{tab:pusht_external}
are continuous scores and cannot be directly interpreted as binary real-robot
success rates.

\paragraph{Diffusion Policy baseline.}
We use the official Diffusion Policy implementation~\citep{chi2023diffusion},
adapted to the Kinova Gen3 observation and action interfaces. Its conditional
one-dimensional U-Net and randomly initialized ResNet-18 visual encoder
with Group Normalization are trained jointly. The observation, action, and
execution settings above also apply to DP. Separate models are trained on
200 T-block demonstrations and 100 box-uprighting demonstrations.
Table~\ref{tab:dp_real_configuration} lists the DP-specific optimization
and sampling settings, separately from the GFC settings below.

Checkpoints are saved every 50 epochs. For each task, evaluation uses
the EMA checkpoint with the lowest validation denoising loss.
The final 100 evaluation trials are excluded from checkpoint selection.
The success rates in Table~\ref{tab:real_robot_success} correspond to
these selected checkpoints under the configuration specified in
Table~\ref{tab:dp_real_configuration}.
This procedure provides task-specific, validation-based checkpoint
selection.

\begin{table}[t]
\centering\small
\caption{\rev{Diffusion Policy configuration for both real-robot tasks.}}
\label{tab:dp_real_configuration}
\begin{tabular}{@{}p{0.30\linewidth}p{0.65\linewidth}@{}}
\toprule
Setting & Configuration \\
\midrule
Architecture & Conditional 1D U-Net; ResNet-18 with Group Normalization;
randomly initialized encoder trained jointly with the denoiser \\
Observation and action & Two RGB/proprioception observations; normalized
Cartesian increments; predict 16 actions, execute eight; 50\,Hz execution \\
Optimizer & AdamW; learning rate $10^{-4}$; betas $(0.95,0.999)$;
weight decay $10^{-6}$ \\
Training & Batch size 64; 3,000 epochs per task; cosine learning-rate decay
after 500 warm-up updates \\
Diffusion training & Noise-prediction MSE; 100 diffusion steps;
squared-cosine noise schedule \\
Inference & Standard-Gaussian initialization; 16 DDIM sampling steps;
EMA parameters \\
Checkpoint selection & Saved every 50 epochs; lowest validation denoising
loss, selected independently for each task \\
\bottomrule
\end{tabular}
\end{table}

\paragraph{More detailed experimental results}
For T-block pushing, we vary the difficulty across three settings: pushing along an unobstructed route, pushing around a bowl,
and pushing around both a bowl and an additional object. We conduct 20,
40, and 40 trials in these settings, respectively. GFC succeeds in all
20 unobstructed trials, 35 of 40 trials with the bowl, and 32 of 40 trials
with both obstacles, yielding 87 successes overall. Diffusion Policy
succeeds in only two trials, both in the unobstructed setting.

\begin{figure*}[h]
    \centering
    \includegraphics[width=0.88\textwidth]{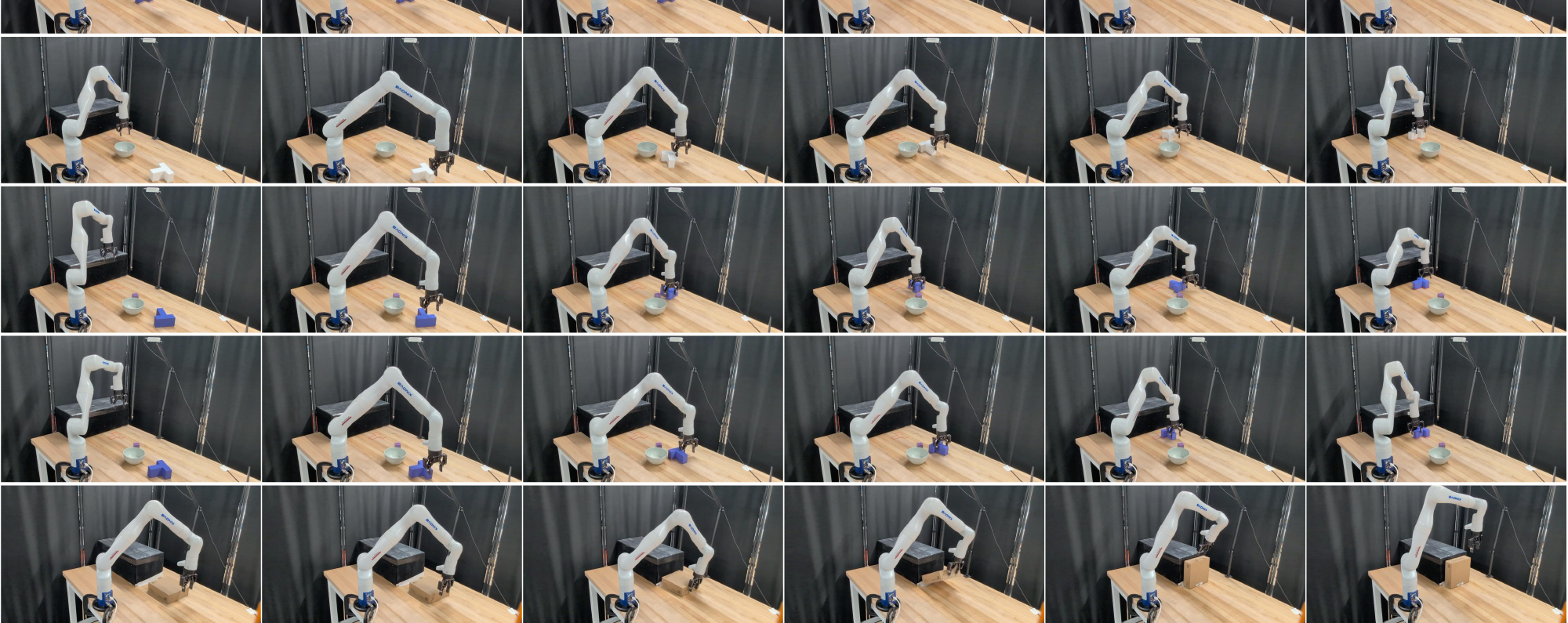}

    \vspace{20pt}

    \includegraphics[width=0.88\textwidth]{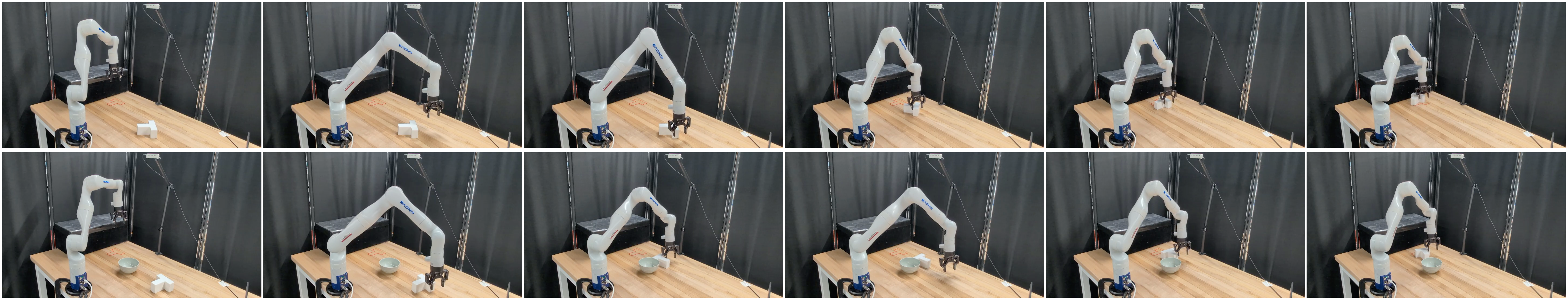}

    \caption{Real-robot outcomes for GFC.
    The top image shows successful trials, and the bottom image shows
    failed trials across varied object poses and obstacle arrangements.}
    \label{fig:real_robot_outcomes}
\end{figure*}

We also evaluate box uprighting, which requires rotating a flat cardboard
box into an upright configuration. GFC succeeds in 75 of 100 trials,
whereas Diffusion Policy does not succeed in any trial. Figure \ref{fig:real_robot_outcomes} shows representative successful and failed
executions. Table~\ref{tab:real_robot_success} summarizes the results
across task settings.

\begin{table}[h]
    \centering
    \small
    \caption{Real-robot success counts for GFC and Diffusion Policy.}
    \label{tab:real_robot_success}
    \begin{tabular}{lcc}
        \toprule
        Task setting & GFC & Diffusion Policy \\
        \midrule
        T-block: unobstructed route & $20/20$ & $2/20$ \\
        T-block: bowl obstacle & $35/40$ & $0/40$ \\
        T-block: bowl and object obstacles & $32/40$ & $0/40$ \\
        \midrule
        T-block pushing (overall) & $87/100$ & $2/100$ \\
        Box uprighting & $75/100$ & $0/100$ \\
        \bottomrule
    \end{tabular}
\end{table}

\paragraph{GFC training.}
Training follows four stages. First, the cross-segment predictor is trained
on reference corruptions. Its parameters are then frozen while the response
metric is fitted using structured probes. Third, the final refined forward
process is frozen and generates adjacent pairs for reverse-policy training
with Eq.~\ref{eq:reverse_residual_objective}. Finally, the trained reverse
policy's observation encoder is frozen and used to condition the terminal
source described below. Source fitting updates neither the forward process
nor the reverse policy.

The training configuration uses the Adam optimizer with a learning rate of $10^{-4}$ and a batch size of 64.
The response predictor, response metric, and reverse policy are trained for 50, 50, and 500 epochs, respectively. The forward chain uses five corruption steps, with four internal integration steps per random metric transition.
The learned response operator has a maximum rank of four, and its fitting procedure uses eight structured probes with perturbation scale
$\delta=0.06$
and refinement weight
$\alpha=8$.

\paragraph{Conditional terminal source.}
Let $\mathbf x_T\in\mathbb R^D$ be a flattened terminal action chunk in the
normalized Cartesian action-increment representation; $T$ denotes the
terminal forward level, so $\mathbf x_T=\mathbf x_K$. The condition $c$
contains the visual and proprioceptive observations available to the policy.
The source is a five-component conditional Gaussian mixture:
\begin{equation}
r_\eta(\mathbf x_T\mid c)
=\sum_{m=1}^{M}\pi_{\eta,m}(c)
\mathcal N\!\left(\mathbf x_T;
\mu_{\eta,m}(c),\Sigma_{\eta,m}(c)\right),\qquad M=5.
\label{eq:robot_source_gmm}
\end{equation}
The frozen observation encoder of the trained reverse policy feeds an MLP
with two hidden layers of 256 units each. The MLP predicts the mixture
weights, means, and full covariance parameters for the complete chunk.
Weights use softmax, and
\begin{equation}
\Sigma_{\eta,m}(c)
=L_{\eta,m}(c)L_{\eta,m}(c)^\top+10^{-6}I_D,
\label{eq:robot_source_covariance}
\end{equation}
where $L_{\eta,m}$ is lower triangular. Each component models the joint
chunk, including correlations across action dimensions and time steps.

Demonstrations are separated into training and validation sets before
corruption; every action chunk and corruption derived from one demonstration
remains in the same split. For each training action-chunk--observation pair
$(\mathbf x_0^{(i)},c_i)$, we generate $B=8$ independent terminal samples
$\mathbf x_T^{(i,b)}$ using the final frozen forward process. Each sample
retains its originating observation condition. The source minimizes
conditional negative log-likelihood:
\begin{equation}
\mathcal L_{\mathrm{source}}(\eta)
=-\frac{1}{NB}\sum_{i=1}^{N}\sum_{b=1}^{B}
\log r_\eta(\mathbf x_T^{(i,b)}\mid c_i),
\label{eq:robot_source_nll}
\end{equation}
where $N$ is the number of training action-chunk--observation pairs, not
the number of demonstrations. Source fitting uses Adam with learning rate
$10^{-4}$, batch size 64, and at most 100 epochs; the checkpoint with the
lowest validation NLL is selected. This validation criterion evaluates the
terminal density fit and is separate from robot task success.

At inference, the current observation determines the mixture parameters.
Sample $m\sim\operatorname{Categorical}(\pi_\eta(c))$ and
$\epsilon\sim\mathcal N(0,I_D)$, then construct
\begin{equation}
\mathbf x_T=\mu_{\eta,m}(c)+C_{\eta,m}(c)\epsilon,
\qquad C_{\eta,m}C_{\eta,m}^{\top}=\Sigma_{\eta,m}.
\label{eq:robot_source_sampling}
\end{equation}
Here $C_{\eta,m}$ is a Cholesky factor of the complete covariance, including
the diagonal floor. Reshape this sample into an action chunk and apply the
reverse updates in Eq.~\ref{eq:reverse_residual_sampling}. No clean or corrupted
test demonstration is required. The Gaussian auxiliary variable $\epsilon$
is transformed into the conditional mixture source; it does not make that
source a standard Gaussian. Source-fitting error remains part of the complete
generator's approximation error.

\paragraph{Terminal-source validation.}
We evaluate the same five-component source checkpoint used
in the reported robot experiments.
Conditional negative log-likelihood is measured on terminal
samples generated from the existing validation demonstrations
using fresh forward-process randomness, and is normalized
by the action-chunk dimension.
The source and reverse-policy parameters remain fixed during
this evaluation. This diagnostic assesses terminal-source
fitting separately from the robot success rates reported in
Table~\ref{tab:real_robot_success}.

\paragraph{Compute and runtime.}
Training is performed on one NVIDIA RTX 4090 GPU. The recorded GFC training
times are 4 hours for T-block pushing and 3 hours for box uprighting,
including response-predictor and metric fitting. The recorded batch-one
latency is 35\,ms for observation encoding and reverse sampling.
These measurements are not a separate timing breakdown of conditional
source fitting or source sampling.

\end{document}

%% file: math_commands.tex
\usepackage{amsmath,amsfonts,bm}

\def\eqref#1{equation~\ref{#1}}

\def\1{\bm{1}}

\DeclareMathAlphabet{\mathsfit}{\encodingdefault}{\sfdefault}{m}{sl}
\SetMathAlphabet{\mathsfit}{bold}{\encodingdefault}{\sfdefault}{bx}{n}

